\documentclass[letterpaper]{article} 
\usepackage{aaai2027}  
\usepackage[hyphens]{url}  
\usepackage{graphicx} 
\usepackage{natbib}  
\usepackage{caption} 
\usepackage{algorithm}
\usepackage{algorithmic}

\usepackage{newfloat}
\usepackage{listings}
\DeclareCaptionStyle{ruled}{labelfont=normalfont,labelsep=colon,strut=off} 
\floatstyle{ruled}
\newfloat{listing}{tb}{lst}{}
\floatname{listing}{Listing}

\usepackage{booktabs}

\usepackage{amsmath}
\usepackage{amssymb}
\usepackage{multirow}
\usepackage{tabularx}
\usepackage{array}

\usepackage{xcolor}

\newcolumntype{Z}{>{\raggedright\arraybackslash}X}

\newcolumntype{C}[1]{>{\centering\arraybackslash}m{#1}}
\newcolumntype{L}[1]{>{\raggedright\arraybackslash}m{#1}}
\newcolumntype{Y}{>{\centering\arraybackslash}X}

\title{InVEST: Steering from Internal Visual Evidence to Mitigate Hallucinations \\ in Large Vision-Language Models}
\author{
    Zhenyu Ding\textsuperscript{\rm 1},
    Tengyue Xiao\textsuperscript{\rm 1},
    Fengyuan Li\textsuperscript{\rm 2},
    Dengpeng Wu\textsuperscript{\rm 1},\\
    Zixuan Chen\textsuperscript{\rm 1},
    Yuechen Lin\textsuperscript{\rm 1},
    Haoying Wang\textsuperscript{\rm 1},
    Ning Ding\textsuperscript{\rm 1}\corresponding
}
\affiliations{
    \textsuperscript{\rm 1}State Key Laboratory of Human-Machine Hybrid Augmented Intelligence,\\
    Institute of Artificial Intelligence and Robotics, Xi'an Jiaotong University\\
    \textsuperscript{\rm 2}School of Information and Communication Engineering, Xi'an Jiaotong University\\
    \{dzyxjtu,748984521,lifengyuan,climbroc,2204411669,2203513477,whywhy\}@stu.xjtu.edu.cn, ding.ning@xjtu.edu.cn
}

\begin{document}

\maketitle

\begin{abstract}

Visual hallucination remains a major reliability challenge for large vision-language models (LVLMs). Existing mitigation methods either incur repeated multimodal computations or rely on external control signals outside the input sample. 
We instead investigate whether hallucination can be mitigated using visual evidence already present in the model's internal trajectory. Our analysis reveals two complementary patterns: LM-head semantics identify query-conditioned visual coordinates more reliably than raw attention, while correct predictions exhibit stronger evidence-support recovery across decoder depth than hallucinatory ones.
Building on these insights, we propose \textbf{InVEST}, a training-free framework that steers LVLM generation using internal visual evidence from the current image--instruction pair. 
InVEST grounds query-relevant semantics in current visual states and constructs a sample-specific evidence subspace.
During generation, it monitors prompt-calibrated evidence support and intervenes only when the support deficit worsens. 
Each update remains within the evidence span and admits a unique closed-form minimum-norm solution under the KKT conditions, enabling selective steering without iterative optimization or additional multimodal forward passes.
Extensive experiments on hallucination and general multimodal benchmarks demonstrate that InVEST consistently improves visual faithfulness while preserving broad multimodal capabilities across diverse LVLMs.
In particular, InVEST improves MME by $23.90$ points on LLaVA-1.5-7B.
Experimental code and data are available at \url{https://github.com/alexzdy/InVEST}.
\end{abstract}

\section{Introduction}
\label{sec:introduction}

Large Vision-Language Models (LVLMs) excel at visual understanding and reasoning~\cite{llava,blip2,qwen25vl}. Yet their responses can contain objects,
attributes, or relations that are not supported by the input image, a failure known as \emph{visual hallucination}~\cite{pope,chair}. Hallucination is particularly difficult to diagnose because a wrong answer does not necessarily mean that the relevant image content was never encoded. Visual evidence may remain present in intermediate visual-token states while the representation that actually drives generation gradually underuses it. Once this happens, the decoder can follow a linguistically plausible continuation that is weakly tied to the image~\cite{vcd,revis}.

\begin{figure}[t]
    \centering
    \includegraphics[width=\columnwidth]{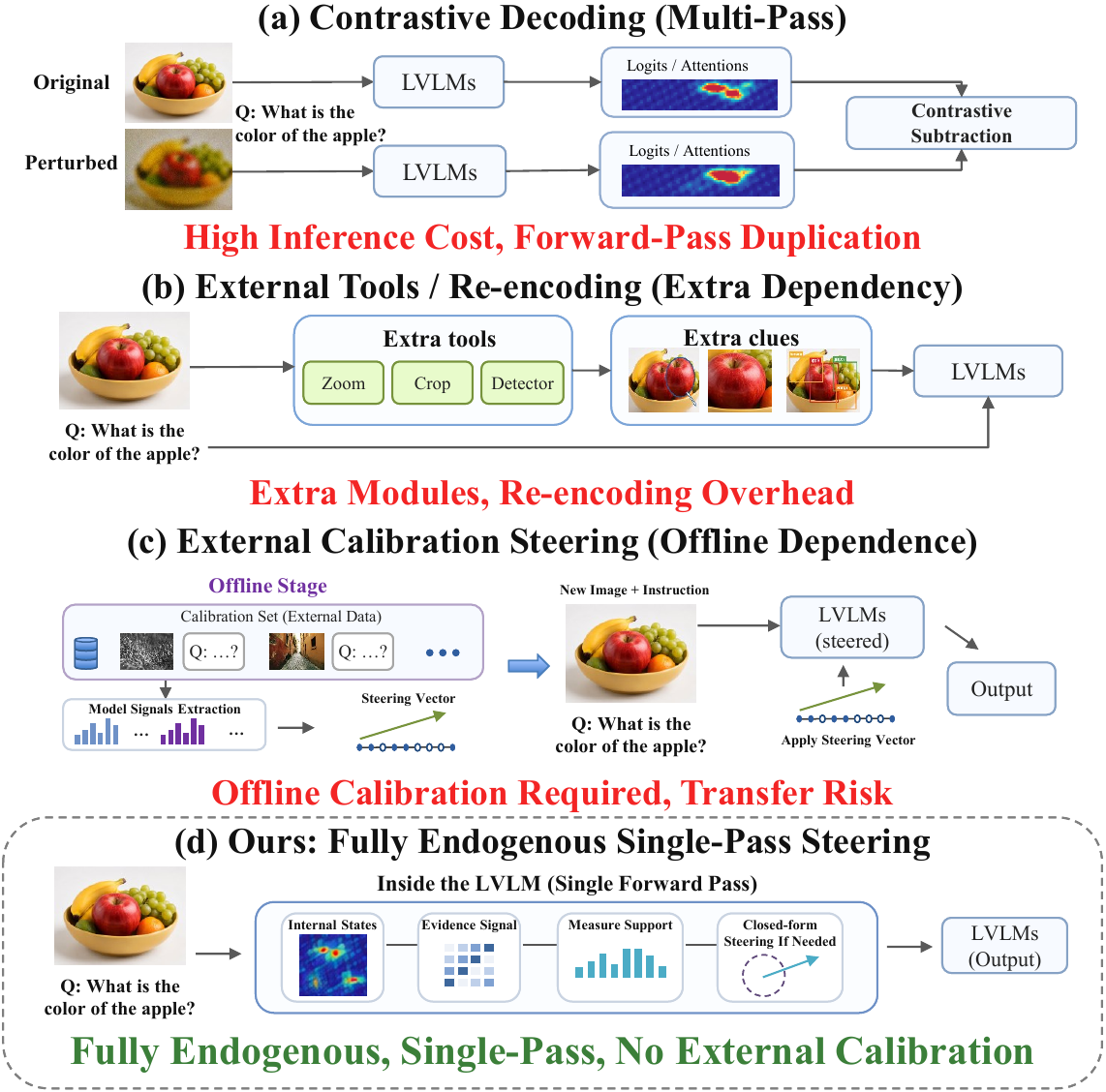}
    \caption{Representative inference-time paradigms for hallucination
    mitigation. InVEST constructs sample-specific visual evidence and its
    steering rule within the current multimodal trajectory, without additional multimodal branches, external visual tools, or offline calibration.}
    \label{fig:teaser}
\end{figure}

Training-time alignment~\cite{rafailov2023direct,rlhf_hallu} can improve visual faithfulness but requires additional supervision and parameter optimization, making inference-time mitigation attractive for frozen LVLMs. As shown in Figure~\ref{fig:teaser}, existing methods mainly follow three routes. Contrastive decoding compares predictions under original and perturbed inputs, incurring repeated multimodal computation~\cite{vcd,icd}. Tool-augmented approaches localize candidate regions and re-encode cropped, zoomed, or detected views~\cite{zhang2025mllms,carvalho2026cropvlm}. Representation-level interventions directly modify hidden states using directions, heads, or layers typically identified from a separate calibration set~\cite{viti,prefill_intervention,revis}. Although effective, these methods either alter the native inference path or rely on control signals not tailored to the current image--instruction pair.

Recent work instead mitigates hallucination within the fused residual stream. HulluEdit~\cite{hulluedit} constructs online hidden-state subspaces to preserve visual evidence, while BRACS~\cite{bracs} models grounding degradation through a barrier-regulated closed-form correction. Together, they establish internal steering as a lightweight alternative to repeated decoding and externally calibrated control mechanisms. However, broad visual subspaces may retain background and task-irrelevant patterns, while indiscriminate intervention across layers or tokens may perturb already grounded states. Fixed directions and intervention depths can therefore amplify irrelevant evidence or disrupt correct predictions.

The central challenge is consequently not to increase visual activation in
general, but to resolve three coupled questions from the current sample:
\emph{what} internal visual evidence is relevant to the instruction,
\emph{when} its influence on the decision state is weakening, and \emph{how} to
restore that influence with minimal disturbance. We first examine the first two
questions through read-only probes that leave model parameters and hidden states
unchanged. LM-head affinity provides visual coordinates that respond strongly
when the queried concept changes while remaining stable under
meaning-preserving reformulations. Moreover, correct and erroneous responses
are distinguished less by a universal amount of visual support than by how that
support evolves through decoder depth, with successful responses showing
stronger late-layer recovery. These observations motivate a
\emph{construct--monitor--steer} principle: construct evidence for the current
instruction, monitor whether the evolving decision state continues to use it,
and steer only when the corresponding support deteriorates.

We realize this principle through \textbf{InVEST} (Internal Visual Evidence Steering), which proceeds in three stages. 
InVEST first grounds
instruction-conditioned LM-head reads in the current visual states, yielding a
sample-specific evidence subspace rather than a globally calibrated direction.
It then measures how strongly the decision state occupies this subspace relative
to prompt states at the same layer and activates steering only when the support
deficit worsens. At an active location, InVEST derives an evidence-contained
direction and applies the smallest bounded update that achieves the requested
directional progress. The update admits a closed-form solution through the KKT
conditions, so the controller requires neither iterative optimization nor an
extra multimodal forward branch.

Our contributions are summarized as follows:
\begin{itemize}
    \item We identify two internal signatures of reliable grounding:
    query-conditioned LM-head affinity and cross-layer evidence-support recovery.
    \item We propose InVEST, a training-free framework that performs
    sample-specific evidence construction, prompt-calibrated monitoring, and
    event-triggered minimum-norm steering with a closed-form KKT solution.
    \item Extensive experiments on hallucination and general multimodal
    benchmarks demonstrate that InVEST achieves superior performance and
    efficiency over existing training-free baselines.
\end{itemize}

\begin{figure*}[t]
    \centering
    \includegraphics[width=0.98\textwidth]{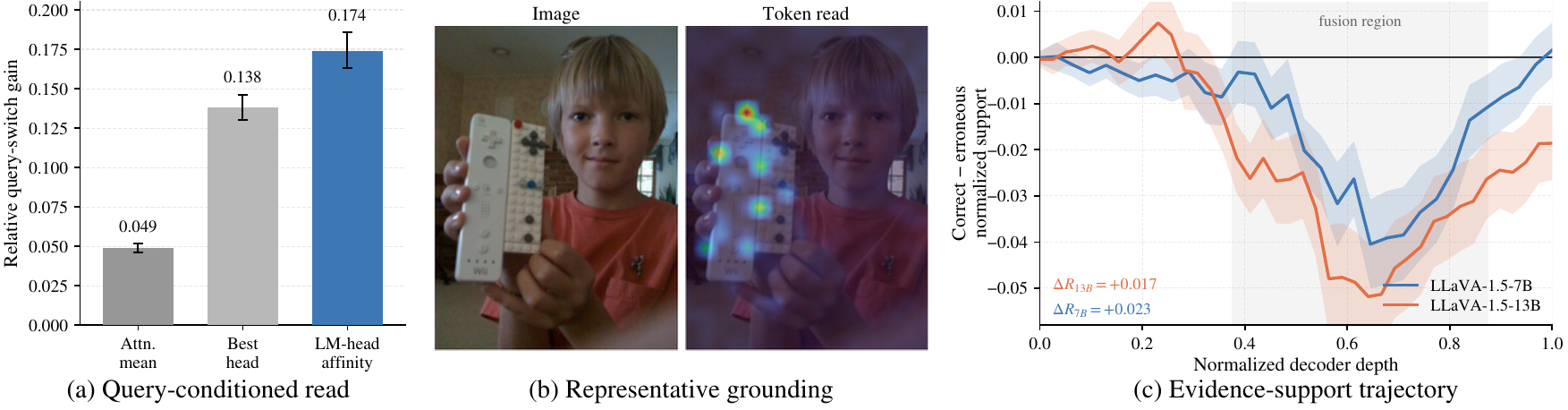}
    \caption{Motivating observations from frozen, unsteered models. (a)~LM-head affinity
    is more query-responsive than attention alternatives. (b)~A representative queried-token affinity map. (c)~Correct predictions show stronger late-layer evidence-support recovery than erroneous ones.}
    \label{fig:preliminary}
\end{figure*}

\section{Preliminaries}
\label{sec:preliminaries}

\subsection{Autoregressive Large Vision-Language Models}
\label{sec:preliminary_lvlm}

We consider a prefix-based autoregressive LVLM with a visual encoder
$f_{\mathrm{vis}}$, a connector $g$, and a decoder-only language model
~\cite{llava,blip2,qwen25vl}. Given an image $I$ and an instruction
$Q=(q_1,\ldots,q_{N_Q})$, the model forms the multimodal prefix
\begin{equation}
    \mathbf H^{(0)}
    =\big[g(f_{\mathrm{vis}}(I));E_{\mathrm{text}}(Q)\big]
    \in\mathbb R^{(N_V+N_Q)\times d},
    \label{eq:multimodal_prefix}
\end{equation}
where $N_V$ and $N_Q$ are the visual and instruction token counts. Once the prefix enters the decoder, all positions evolve in the same fused residual stream. At layer $\ell$, we denote the visual states by
$\mathbf V_\ell=[\mathbf v_{\ell1},\ldots,\mathbf v_{\ell N_V}]^\top$, the
instruction states by
$\mathbf U_\ell=[\mathbf u_{\ell1},\ldots,\mathbf u_{\ell N_Q}]^\top$, and the
last prompt-position state by $\mathbf x_\ell\in\mathbb R^d$.
With the model's final normalization layer $\mathcal N$ and
LM-head weight matrix $W_{\mathrm{out}}$,
the first response token is predicted by
\begin{equation}
    p_\theta(y_1\mid I,Q)
    =\operatorname{softmax}\!\left(
    \mathbf W_{\mathrm{out}}\mathcal N(\mathbf x_L)\right),
    \label{eq:first_token_distribution}
\end{equation}
and later tokens follow standard KV-cached decoding.

The presence of visual tokens alone does not guarantee grounded generation~\cite{hulluedit,revis}. Two distinct failures are possible: the relevant evidence may never be represented, or it may remain in $\mathbf V_\ell$ while the evolving decision state $\mathbf x_{t,\ell}$ ceases to use it. The former calls for stronger perception;
the latter can potentially be corrected through internal steering. Before
designing such a controller, we therefore ask whether frozen LVLM states expose
both the evidence required by the current instruction and the depth at which its
influence begins to weaken.

\subsection{Motivating Observations}
\label{sec:preliminary_analysis}

We probe unsteered LLaVA-1.5~\cite{llava15}, using one standard prefill per example. Annotations are reserved solely for probe evaluation. A useful internal signal should vary with the queried visual concept and indicate how strongly that concept is retained by the decision state across layers.

\paragraph{Query-conditioned visual coordinates.}
For instruction token $q_i$ and visual state $\mathbf v_{\ell j}$, we reuse the
model's output vocabulary as a semantic readout:
\begin{equation}
    S_{ij}^{(\ell)}
    =\mathbf w_{q_i}^{\top}\mathcal N(\mathbf v_{\ell j}),
    \label{eq:semantic_affinity}
\end{equation}
where $\mathbf w_{q_i}$ is the LM-head row associated with $q_i$. On 200
same-image query quartets, we measure the response to changing the target object
after subtracting the drift caused by paraphrasing the same question.
Figure~\ref{fig:preliminary}~(a) shows that LM-head affinity attains a relative
query-switch gain of $0.174$, compared with $0.049$ for head-averaged attention
and $0.138$ for a post-hoc best head. The qualitative probe in
Figure~\ref{fig:preliminary}~(b) further shows that an individual queried token
can retain localized visual coordinates. The object token is exposed only for
this diagnostic; the method aggregates all instruction-token reads and estimates
their reliability internally.

\paragraph{Evidence support is dynamic.}
Semantic coordinates are useful only if the decision state continues to retain
the evidence they identify. To study this, we form a read-only grounded basis
$\mathbf Q_\ell$ from the current visual states using the construction formalized below. We measure
\begin{equation}
\begin{aligned}
    s_\ell =\|\mathbf Q_\ell^\top\mathbf x_\ell\|_2, \quad
    \tau_\ell=\operatorname{Quantile}_{q_\tau}
    \left(\left\{\|\mathbf Q_\ell^\top\mathbf u_{\ell i}\|_2
    \right\}_{i=1}^{N_Q}\right),
\end{aligned}
\label{eq:preliminary_support}
\end{equation}
and plot the normalized quantity
$\bar s_\ell=s_\ell/\max(\tau_\ell,\epsilon)$. For held-out MME pairs sharing
the same image but producing one correct and one erroneous answer,
Figure~\ref{fig:preliminary}~(c) reports the paired difference through decoder
depth. Both LLaVA-1.5-7B and 13B exhibit a markedly stronger late-layer recovery
for correct predictions; shaded bands in Figure~\ref{fig:preliminary}~(c) denote
bootstrap 95\% confidence intervals. What matters is not a fixed support threshold, but whether support recovers or deteriorates as the state propagates.

\section{Methodology}
\label{sec:method}

\begin{figure*}[t]
    \centering
    \includegraphics[width=0.96\textwidth]{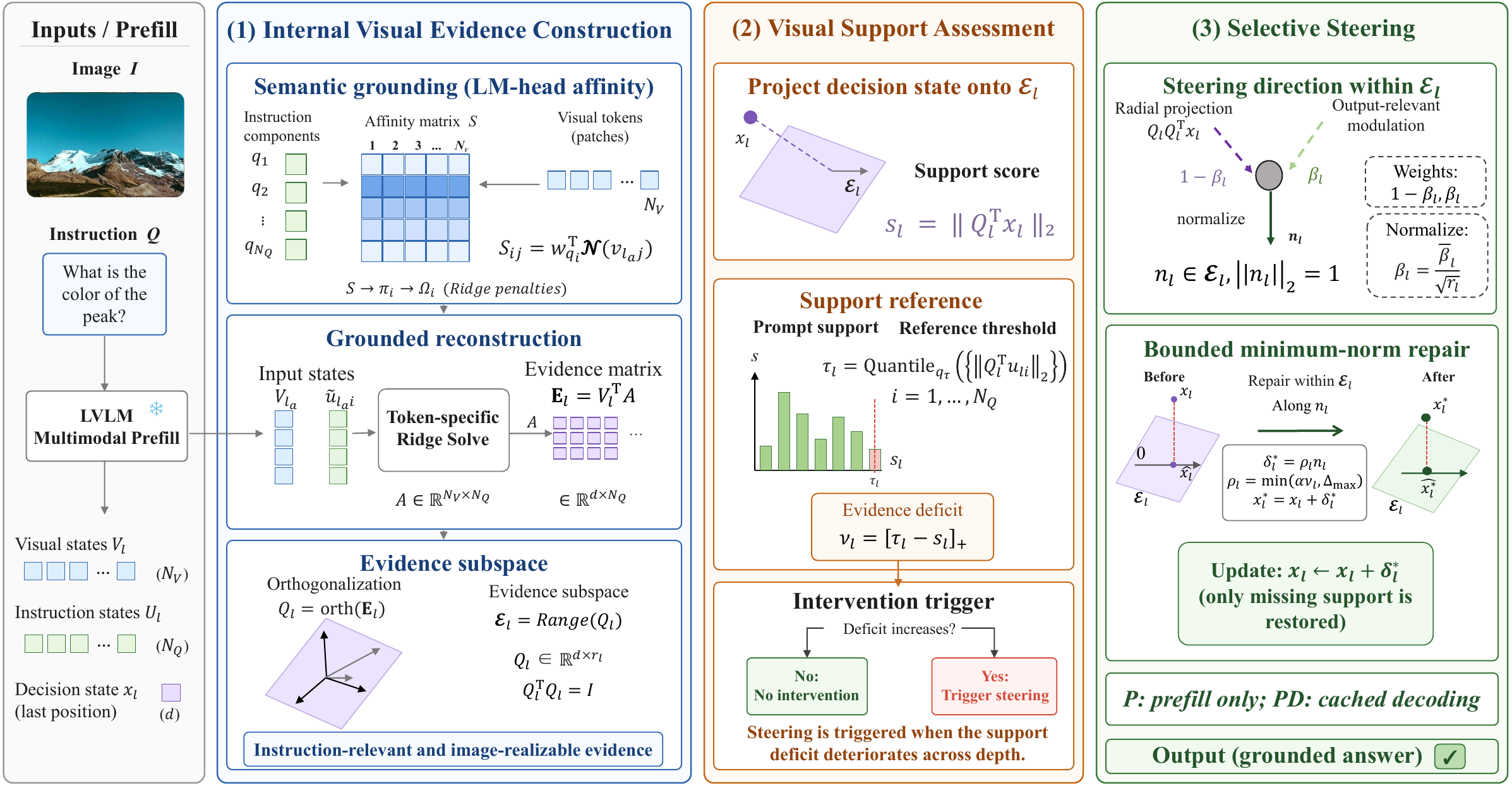}
    \caption{Overview of InVEST. The current multimodal prefill is used to
    (1)~construct instruction-conditioned visual evidence, (2)~monitor its
    prompt-calibrated support and identify locations where the deficit worsens,
    and (3)~apply a bounded, KKT-derived minimum-norm update within the evidence span.}
    \label{fig:main}
\end{figure*}

Motivated by the above observations, we design \textbf{InVEST} as a
sample-conditioned steering controller for the fused residual stream of a
frozen LVLM, as illustrated in Figure~\ref{fig:main}. 
InVEST derives sample-specific evidence from the mandatory multimodal prefill and selectively
reinforces it when the model no longer maintains sufficient visual support.
This construct--monitor--steer paradigm mitigates visually unsupported
generation while largely preserving the model's native inference process.
The complete algorithm and implementation details are provided in Appendix~B.

\begin{table*}[t]
\centering
{\small
\setlength{\tabcolsep}{2.4pt}
\renewcommand{\arraystretch}{0.95}
\begin{tabular*}{\textwidth}{@{\extracolsep{\fill}}ll*{10}{c}@{}}
\toprule
\multirow{2}{*}{Subset}
& \multirow{2}{*}{Method}
& \multicolumn{2}{c}{LLaVA-1.5-7B}
& \multicolumn{2}{c}{LLaVA-1.5-13B}
& \multicolumn{2}{c}{Qwen2.5-VL-3B}
& \multicolumn{2}{c}{Qwen2.5-VL-7B}
& \multicolumn{2}{c}{InstructBLIP} \\
\cmidrule(lr){3-4}
\cmidrule(lr){5-6}
\cmidrule(lr){7-8}
\cmidrule(lr){9-10}
\cmidrule(lr){11-12}
&  & Acc. & F1 & Acc. & F1 & Acc. & F1 & Acc. & F1 & Acc. & F1 \\
\midrule

\multirow{9}{*}{Random}
& Vanilla
& 88.50 & 87.33
& 88.37 & 87.13
& 88.70 & 87.40
& 88.73 & 87.43
& 87.30 & 85.96 \\
& VCD
& 87.33 & 86.33
& 87.63 & 86.71
& 86.80 & 85.72
& 87.50 & 86.40
& 83.90 & 81.86 \\
& OPERA
& 87.93 & 86.57
& 87.93 & 86.72
& 88.70 & 87.40
& 88.10 & 86.63
& 87.07 & \underline{87.13} \\
& INTER
& \underline{90.07} & \underline{90.27}
& \underline{90.67} & \underline{90.57}
& 88.67 & 87.39
& 88.30 & 86.87
& 74.93 & 79.13 \\
& PAI
& 85.73 & 86.27
& 86.47 & 87.19
& 88.87 & 87.63
& 87.40 & 85.67
& 84.67 & 83.42 \\
& SPIN
& 87.37 & 86.79
& 89.23 & 88.33
& \underline{89.27} & \underline{88.13}
& 88.50 & 87.13
& 85.47 & 83.50 \\
& HulluEdit
& 88.43 & 87.28
& 88.57 & 87.41
& 88.57 & 87.23
& 88.57 & 87.75
& \textbf{88.20} & \textbf{87.70} \\
& BRACS
& 88.73 & 87.72
& 90.27 & 90.32
& 89.07 & 87.86
& \underline{89.43} & \underline{88.38}
& 87.30 & 85.96 \\
\cmidrule(lr){2-12}
& \textbf{InVEST (Ours)}
& \textbf{90.50} & \textbf{90.31}
& \textbf{90.73} & \textbf{90.59}
& \textbf{91.93} & \textbf{91.51}
& \textbf{91.23} & \textbf{90.60}
& \underline{87.33} & 85.97 \\
\midrule

\multirow{9}{*}{Popular}
& Vanilla
& \underline{87.30} & 86.17
& 87.53 & 86.36
& 87.57 & 86.31
& 87.63 & 86.36
& \underline{84.87} & 83.70 \\
& VCD
& 85.67 & 84.83
& 87.00 & 86.23
& 85.30 & 84.35
& 86.20 & 85.20
& 81.93 & 80.09 \\
& OPERA
& 86.80 & 85.51
& 86.73 & 85.53
& 87.40 & 86.13
& 87.13 & 85.69
& 84.20 & \textbf{84.74} \\
& INTER
& 86.83 & \underline{87.47}
& \underline{88.53} & \underline{88.80}
& 87.40 & 86.17
& 87.30 & 85.91
& 70.50 & 76.31 \\
& PAI
& 84.27 & 84.63
& 85.13 & 85.63
& 87.77 & 86.57
& 86.50 & 84.81
& 83.13 & 81.73 \\
& SPIN
& 85.90 & 85.57
& 87.83 & 87.26
& \underline{87.87} & \underline{86.77}
& 87.43 & 86.09
& 84.00 & 82.13 \\
& HulluEdit
& \underline{87.30} & 86.22
& 87.70 & 86.59
& 87.57 & 86.27
& 87.48 & 86.63
& 84.43 & \underline{84.39} \\
& BRACS
& 87.10 & 86.20
& 87.70 & 88.08
& 87.70 & 86.53
& \underline{88.40} & \underline{87.39}
& \underline{84.87} & 83.70 \\
\cmidrule(lr){2-12}
& \textbf{InVEST (Ours)}
& \textbf{88.07} & \textbf{88.53}
& \textbf{89.33} & \textbf{89.30}
& \textbf{89.20} & \textbf{88.93}
& \textbf{89.60} & \textbf{89.06}
& \textbf{85.37} & 84.33 \\
\midrule

\multirow{9}{*}{Adversarial}
& Vanilla
& 83.93 & 84.07
& \underline{85.60} & 84.57
& 86.40 & 85.23
& 86.47 & 85.27
& 83.03 & 82.11 \\
& VCD
& 83.30 & 82.71
& 84.83 & 84.33
& 81.50 & 80.58
& 82.80 & 81.70
& 79.40 & 77.91 \\
& OPERA
& 84.90 & 83.76
& 84.90 & 83.82
& 86.33 & 85.16
& 86.23 & 84.84
& 80.63 & 81.93 \\
& INTER
& 80.90 & 82.80
& 83.90 & 84.96
& 86.37 & 85.21
& 86.30 & 84.97
& 67.87 & 74.66 \\
& PAI
& 80.37 & 82.60
& 83.10 & 84.61
& 86.53 & 85.43
& 85.83 & 84.17
& 81.13 & 79.86 \\
& SPIN
& 83.37 & 84.17
& \textbf{85.97} & \textbf{85.84}
& \textbf{86.70} & \underline{85.67}
& 86.43 & 85.13
& 82.30 & 80.63 \\
& HulluEdit
& \textbf{85.27} & \textbf{84.35}
& \underline{85.60} & 84.65
& \underline{86.57} & 85.33
& 86.30 & 85.06
& 80.93 & 81.55 \\
& BRACS
& 84.60 & 83.92
& 83.33 & 84.49
& 86.53 & 85.46
& \underline{87.17} & \underline{86.25}
& \underline{83.10} & \underline{82.17} \\
\cmidrule(lr){2-12}
& \textbf{InVEST (Ours)}
& \underline{85.17} & \underline{84.23}
& 85.27 & \underline{85.79}
& 86.13 & \textbf{86.27}
& \textbf{87.57} & \textbf{87.19}
& \textbf{83.17} & \textbf{82.21} \\
\bottomrule
\end{tabular*}
}
\caption{POPE object hallucination results across five LVLM
configurations and three evaluation subsets. We report
accuracy and F1 scores in percentages; higher is better.
Bold and underlined values denote the best and second-best
distinct results within each subset--model setting,
respectively. A horizontal rule separates InVEST from the
compared baselines.}
\label{tab:pope-all-models}
\end{table*}

\begin{table}[t]
\centering
{\small
\setlength{\tabcolsep}{1.0pt}
\renewcommand{\arraystretch}{0.93}
\begin{tabular*}{\columnwidth}
{@{\extracolsep{\fill}}l*{8}{c}@{}}
\toprule
\multirow{2}{*}{Method}
& \multicolumn{2}{c}{LLaVA-7B}
& \multicolumn{2}{c}{LLaVA-13B}
& \multicolumn{2}{c}{Qwen-3B}
& \multicolumn{2}{c}{Qwen-7B} \\
\cmidrule(lr){2-3}
\cmidrule(lr){4-5}
\cmidrule(lr){6-7}
\cmidrule(lr){8-9}
& $C_s$ & $C_i$
& $C_s$ & $C_i$
& $C_s$ & $C_i$
& $C_s$ & $C_i$ \\
\midrule

Vanilla
& 51.80 & 14.29
& 47.20 & 13.04
& 42.00 & 8.82
& 36.00 & 8.92 \\

VCD
& 50.80 & 14.52
& 46.80 & 13.22
& 40.60 & 8.65
& 35.40 & 8.78 \\

OPERA
& 50.60 & 14.32
& 47.00 & 13.08
& 40.20 & 8.52
& 34.20 & 8.75 \\

INTER
& 50.20 & 13.95
& 46.80 & 12.98
& 39.60 & 8.42
& 34.20 & 8.68 \\

PAI
& 49.80 & 14.08
& 46.60 & 12.85
& 39.80 & 8.48
& 34.40 & 8.72 \\

SPIN
& 50.40 & 14.02
& 46.60 & 12.78
& 39.20 & \underline{8.35}
& 33.80 & \underline{8.58} \\

HulluEdit
& 52.00 & 14.01
& 48.60 & 12.50
& 44.80 & 8.92
& \underline{33.40} & 8.90 \\

BRACS
& \underline{47.20} & \underline{13.16}
& \underline{45.00} & \underline{12.29}
& \underline{38.80} & 8.73
& 34.20 & 9.31 \\

\midrule
\textbf{InVEST}
& \textbf{47.00} & \textbf{12.28}
& \textbf{43.80} & \textbf{11.25}
& \textbf{36.40} & \textbf{7.35}
& \textbf{31.00} & \textbf{7.55} \\
\bottomrule
\end{tabular*}
}
\caption{CHAIR results with a maximum
generation length of 512 tokens. We evaluate
LLaVA-1.5-7B, LLaVA-1.5-13B, Qwen2.5-VL-3B, and
Qwen2.5-VL-7B.
$C_s$ and $C_i$ denote CHAIR$_s$ and CHAIR$_i$, respectively.
Bold and underlined indicate the best and second-best results.}
\label{tab:chair}
\end{table}

\begin{table*}[!t]
\centering
{\small
\setlength{\tabcolsep}{1.8pt}
\renewcommand{\arraystretch}{0.95}
\begin{tabular*}{\textwidth}{@{\extracolsep{\fill}}
>{\centering\arraybackslash}m{2.35cm}
>{\raggedright\arraybackslash}m{3.05cm}
>{\centering\arraybackslash}m{1.30cm}
>{\centering\arraybackslash}m{1.25cm}
>{\centering\arraybackslash}m{1.15cm}
>{\centering\arraybackslash}m{1.15cm}
>{\centering\arraybackslash}m{1.15cm}
>{\centering\arraybackslash}m{1.15cm}
>{\centering\arraybackslash}m{1.45cm}
@{}}
\toprule
Model
& \multicolumn{1}{c}{Method}
& MME & MM-Vet & MMVP & SEED & LV-W & SQA & TextVQA \\
\midrule

\multirow{7}{2.35cm}{\centering LLaVA-1.5-7B}
& Vanilla
& \underline{1867.34} & 27.43 & 32.67 & 41.02
& 51.20 & \underline{67.92} & \underline{49.16} \\
& VCD
& 1835.33 & 27.75 & 30.00 & \underline{41.28}
& \underline{53.80} & 67.87 & 46.47 \\
& OPERA
& 1828.72 & 28.45 & 32.67 & 41.15
& 50.50 & \underline{67.92} & 44.97 \\
& INTER
& 1616.60 & \underline{29.03} & 26.00 & 41.11
& \underline{53.80} & 66.73 & 46.32 \\
& PAI
& 1734.68 & 28.44 & \textbf{34.00} & 40.67
& 40.80 & 64.85 & 44.74 \\
& SPIN
& 1776.92 & 21.93 & 25.33 & 40.93
& 41.20 & 65.64 & 46.32 \\
\cmidrule(lr){2-9}
& \textbf{InVEST (Ours)}
& \textbf{1891.24} & \textbf{29.49}
& \underline{33.33} & \textbf{41.63}
& \textbf{55.40} & \textbf{68.02}
& \textbf{49.24} \\
\midrule

\multirow{7}{2.35cm}{\centering LLaVA-1.5-13B}
& Vanilla
& \underline{1817.20} & 29.94 & \underline{34.00}
& 44.44 & \underline{58.20}
& \underline{71.15} & \underline{53.29} \\
& VCD
& 1671.51 & 23.72 & 27.33 & 43.92
& 52.70 & 70.35 & 46.77 \\
& OPERA
& 1788.45 & \underline{30.19} & 33.33 & 43.92
& 53.40 & 71.00 & 45.81 \\
& INTER
& 1665.65 & 23.50 & 26.67 & \textbf{45.02}
& 56.10 & 70.30 & 49.05 \\
& PAI
& 1666.69 & 24.72 & 26.67 & 43.70
& 45.00 & 57.61 & 46.95 \\
& SPIN
& 1792.22 & 22.81 & \underline{34.00}
& \underline{44.53} & 43.80 & 66.73 & 49.01 \\
\cmidrule(lr){2-9}
& \textbf{InVEST (Ours)}
& \textbf{1817.91} & \textbf{31.93}
& \textbf{34.67} & \underline{44.53}
& \textbf{59.10} & \textbf{71.64}
& \textbf{53.34} \\
\midrule

\multirow{7}{2.35cm}{\centering Qwen2.5-VL-3B}
& Vanilla
& \underline{2143.23} & 41.80 & \textbf{40.67}
& 68.16 & 79.85 & 78.53 & \underline{79.35} \\
& VCD
& 2080.00 & 38.15 & 36.00 & 66.40
& 78.32 & 78.43 & 72.67 \\
& OPERA
& 2109.32 & \underline{45.05} & 38.00 & 68.03
& 79.45 & 79.18 & 78.51 \\
& INTER
& 2071.46 & 42.66 & 38.00 & 68.12
& \underline{80.84} & 78.83 & 78.52 \\
& PAI
& 2142.43 & 43.21 & \underline{38.67}
& \underline{68.34} & 79.68 & 79.22 & 78.15 \\
& SPIN
& 2133.77 & 40.05 & 36.67 & 68.03
& 79.35 & \underline{79.42} & 78.23 \\
\cmidrule(lr){2-9}
& \textbf{InVEST (Ours)}
& \textbf{2149.99} & \textbf{47.55}
& \underline{38.67} & \textbf{68.38}
& \textbf{84.50} & \textbf{81.21}
& \textbf{79.38} \\
\midrule

\multirow{7}{2.35cm}{\centering Qwen2.5-VL-7B}
& Vanilla
& \underline{2312.07} & 45.06 & 52.00
& \textbf{70.05} & 88.35 & 84.53
& \textbf{84.45} \\
& VCD
& 2200.00 & 49.18 & 42.00 & 68.16
& 86.45 & 84.83 & 78.00 \\
& OPERA
& 2305.45 & 55.83 & \underline{54.67}
& 69.92 & \underline{89.28} & 84.78 & 82.48 \\
& INTER
& 2290.75 & \underline{57.44} & \textbf{55.33}
& 69.83 & 88.12 & \underline{85.13}
& \underline{82.84} \\
& PAI
& 2247.72 & 45.37 & 50.67 & \underline{70.00}
& 87.35 & 84.43 & 80.79 \\
& SPIN
& 2207.83 & 46.28 & 50.67 & 69.65
& 86.82 & 84.18 & 60.08 \\
\cmidrule(lr){2-9}
& \textbf{InVEST (Ours)}
& \textbf{2320.55} & \textbf{59.28}
& 52.00 & 69.92
& \textbf{93.40} & \textbf{88.35}
& \textbf{84.45} \\
\bottomrule
\end{tabular*}
}
\caption{General multimodal benchmark results across four
LVLM configurations. We evaluate MME, MM-Vet, MMVP,
SEEDBench-2 Plus (SEED), LLaVA-Bench in the Wild
(LV-W), ScienceQA (SQA), and TextVQA; higher is better
for all metrics. Bold and underlined values indicate the best
and second-best distinct results within each model group,
respectively.}
\label{tab:general-model-rows}
\end{table*}

\subsection{Internal Visual Evidence Construction}
\label{sec:evidence_construction}

\paragraph{Semantic reads from the LM head.}
Our first motivating observation suggests using LM-head affinity rather than
raw attention as the semantic entry point. At the
first valid anchor layer $\ell_a$, InVEST evaluates
Equation~\eqref{eq:semantic_affinity} for every instruction--visual token pair.
Shared row and column offsets are removed, each instruction row is robustly
scaled, and a row-wise softmax produces a visual-coordinate distribution
$\boldsymbol\pi_i$ for token $q_i$. Because the same LM head maps decoder states
to vocabulary semantics, $\boldsymbol\pi_i$ indicates where the current visual
states express the concept carried by $q_i$; it is a semantic readout rather
than a Transformer attention map.

\paragraph{Grounding semantic coordinates in the image.}
Semantic affinity identifies candidate visual coordinates, but steering must
remain realizable by the current image. 
Let $\widetilde{\mathbf u}_{\ell_a i}$ be the instruction state normalized
and then centered across instruction tokens, and let
$\boldsymbol\Omega_i=\operatorname{Diag}((N_V\boldsymbol\pi_i+\epsilon)^{-1})$.
For each instruction token, we solve
\begin{equation}
    \mathbf a_i
    =\arg\min_{\mathbf a\in\mathbb R^{N_V}}
    \|\mathbf V_{\ell_a}^{\top}\mathbf a
    -\widetilde{\mathbf u}_{\ell_a i}\|_2^2
    +\lambda\mathbf a^{\top}\boldsymbol\Omega_i\mathbf a.
    \label{eq:weighted_ridge}
\end{equation}
High-affinity visual tokens receive smaller penalties, allowing different
instruction tokens to reconstruct different aspects of the same image. The
coefficient matrix
$\mathbf A=[\mathbf a_1,\ldots,\mathbf a_{N_Q}]$ is computed once at the anchor
layer. At each monitored layer, the same coordinates are evaluated on the
current visual states and orthogonalized:
\begin{equation}
    \mathbf E_\ell=\mathbf V_\ell^{\top}\mathbf A,
    \quad
    \mathbf Q_\ell=\operatorname{orth}(\mathbf E_\ell),
    \quad
    \mathbf P_\ell=\mathbf Q_\ell\mathbf Q_\ell^{\top}.
    \label{eq:evidence_subspace}
\end{equation}
The resulting subspace
$\mathcal E_\ell=\operatorname{Range}(\mathbf Q_\ell)$ follows the layer-wise
evolution of the current image while preserving instruction-conditioned visual
coordinates. Semantic readout therefore determines \emph{which} visual
coordinates matter, whereas grounded reconstruction determines \emph{which
hidden-space directions} are supported by the image.

\subsection{Visual Support Assessment}
\label{sec:support_assessment}

The trajectory analysis in Figure~\ref{fig:preliminary} argues against selecting a fixed intervention depth. The prompt reference $\tau_\ell$ in
Equation~\eqref{eq:preliminary_support} is computed once during prefill and
retained for decoding. For the controlled state at step $t$, InVEST
measures
\begin{equation}
    s_{t,\ell}=\|\mathbf Q_\ell^\top\mathbf x_{t,\ell}\|_2,
    \quad
    \nu_{t,\ell}=[\tau_{t,\ell}-s_{t,\ell}]_+.
    \label{eq:token_support_deficit}
\end{equation}
Here $t=0$ denotes prefill and $\tau_{0,\ell}=\tau_\ell$;
the decoding reference $\tau_{t,\ell}$ is specified in Appendix~B.3.
Rather than interpreting every small support value as an error, InVEST compares adjacent valid layers:
\begin{equation}
    I_{t,\ell}
    =\mathbb I\!\left[
    \nu_{t,\ell}>\nu_{t,\ell^-}+\epsilon\right],
    \label{eq:deficit_trigger}
\end{equation}
where $\ell^-$ is the preceding monitored layer; the preceding deficit is initialized to zero for each token. The quantile reference is sample- and layer-specific, while the event rule detects an increase in the raw, prompt-referenced deficit. States whose deficits do not increase are left
unchanged.

\subsection{Selective Evidence-Contained Steering}
\label{sec:selective_steering}

\paragraph{A direction that remains inside the evidence span.}
The subspace specifies admissible directions, but its reconstructed components
need not contribute equally to the current decision. We project each column of
$\mathbf E_\ell$ into $\mathcal E_\ell$ and normalize it to
$\mathbf c_{\ell i}$. 
Nonnegative weights $\omega_{t,\ell i}$, with
$\sum_i\omega_{t,\ell i}=1$, combine two internal signals:
reconstruction reliability with the corresponding instruction state and relevance to the current state $\mathbf x_{t,\ell}$ (Appendix~B.3).
The resulting evidence frame is
\begin{equation}
    \mathbf F_{t,\ell}
    =\sum_i\omega_{t,\ell i}
    \mathbf c_{\ell i}\mathbf c_{\ell i}^{\top}.
    \label{eq:evidence_frame}
\end{equation}
The full projector $\mathbf P_\ell$ supplies a stable radial component, whereas
$\mathbf F_{t,\ell}$ emphasizes evidence components that are both reliable and
relevant to the current decision. We first form the rank-normalized operator
\begin{equation}
    \mathbf M_{t,\ell}
    =(1-\beta_\ell)\mathbf P_\ell
    +\beta_\ell\mathbf F_{t,\ell},
    \label{eq:steering_operator}
\end{equation}
where $\bar\beta_\ell$ is computed from weight concentration and confidence (Appendix~B.3), $\beta_\ell=\bar\beta_\ell/\sqrt{r_\ell}$,
and $r_\ell=\operatorname{rank}(\mathbf Q_\ell)$.
The steering direction can be written as
\begin{equation}
    \mathbf n_{t,\ell}
    =\operatorname{normalize}(\mathbf M_{t,\ell}\mathbf x_{t,\ell}).
    \label{eq:steering_direction}
\end{equation}
Here, $\operatorname{normalize}$ denotes $\ell_2$ normalization to unit length. 
Since both operators act within $\mathcal E_\ell$, the direction satisfies
$\mathbf n_{t,\ell}\in\mathcal E_\ell$. Rank normalization prevents the
selective modulation budget from growing with subspace dimension (Appendix~B.2), while the radial term provides a stable fallback when token-specific evidence is diffuse.

\paragraph{KKT-derived bounded repair.}
At an active prefill location, InVEST requests the bounded directional progress
\begin{equation}
    \rho_{t,\ell}
    =I_{t,\ell}\min(\alpha\nu_{t,\ell},\Delta_{\max}),
    \label{eq:repair_budget}
\end{equation}
where $\alpha$ is the repair strength and $\Delta_{\max}$ caps the update norm. It then chooses the smallest state modification that attains this progress:
\begin{equation}
\begin{aligned}
    \min_{\boldsymbol\delta_{t,\ell}}\quad
    &\frac{1}{2}\|\boldsymbol\delta_{t,\ell}\|_2^2\\
    \text{s.t.}\quad
    &\mathbf n_{t,\ell}^{\top}\boldsymbol\delta_{t,\ell}
    \ge\rho_{t,\ell}.
\end{aligned}
    \label{eq:kkt_problem}
\end{equation}
Because $\|\mathbf n_{t,\ell}\|_2=1$, KKT stationarity and complementary
slackness make the constraint tight and give the unique closed-form solution
\begin{equation}
    \boldsymbol\delta_{t,\ell}^{\star}
    =\rho_{t,\ell}\mathbf n_{t,\ell},
    \quad
    \mathbf x_{t,\ell}\leftarrow
    \mathbf x_{t,\ell}+\boldsymbol\delta_{t,\ell}^{\star}.
    \label{eq:kkt_repair}
\end{equation}
The intervention is therefore bounded, remains within the evidence span, and
requires no iterative optimization. It is the exact minimum-norm solution of the
local directional constraint, rather than an exact projection onto a nonlinear
radial-support set.

\paragraph{Two inference policies.}
Both policies share the same prefill evidence construction. 
\emph{InVEST-P} confines monitoring and repair to prefill, followed by native KV-cached decoding. 
\emph{InVEST-PD} reuses the cached evidence geometry during generation, re-evaluates support and decision relevance for $\mathbf x_{t,\ell}$ through the cached operator $\mathbf M_{0,\ell}$, and applies the same event-triggered closed-form repair when the token-wise deficit worsens (Appendix~B.3). Semantic affinity and ridge coordinates are not recomputed
at each token. Unless otherwise stated, all experiments use InVEST-PD.

\section{Experiments}

\subsection{Experimental Setup}

\paragraph{Models.}
We evaluate InVEST on LLaVA-1.5-7B/13B~\cite{llava15},
Qwen2.5-VL-3B/7B/32B-Instruct~\cite{qwen25vl}, and
InstructBLIP-Vicuna-7B~\cite{instructblip}. Beyond parameter scale, these
families differ substantially in how visual information enters the language
model: MLP projection, spatial token merging, and Q-Former, respectively. They therefore provide a stringent test of whether InVEST depends on a particular visual-token layout. All model parameters remain frozen;
Qwen2.5-VL-32B is used separately to examine scaling behavior.

\paragraph{Baselines.}
We compare with representative inference-time baselines:
VCD~\cite{vcd} for contrastive decoding;
OPERA~\cite{opera}, PAI~\cite{pai}, and SPIN~\cite{spin}
for attention-based regulation;
INTER~\cite{inter} for interaction-guided sampling;
and HulluEdit~\cite{hulluedit} and BRACS~\cite{bracs}
for internal state intervention.
The unmodified backbone is denoted \emph{Vanilla}.
These baselines span output-, attention-, and hidden-state-level interventions.

\paragraph{Benchmarks and Metrics.}
We evaluate both visual faithfulness and retained multimodal capability.
POPE~\cite{pope} tests object existence under random, popular, and adversarial
negative sampling, whereas CHAIR~\cite{chair} measures object hallucination in
open-ended captions. We report Accuracy and F1 for POPE and CHAIR$_s$/CHAIR$_i$
for CHAIR under maximum generation lengths of 64 and 512 tokens. General
capability is assessed on MME~\cite{mme}, MM-Vet~\cite{mmvet},
MMVP~\cite{mmvp}, SEEDBench-2 Plus~\cite{seedbench2plus},
LLaVA-Bench-in-the-Wild~\cite{llava}, ScienceQA~\cite{scienceqa},
and TextVQA~\cite{textvqa}. Full dataset protocols,
implementation details, and hyperparameters are provided in Appendix~C.

\subsection{Main Results}

\paragraph{Hallucination Benchmarks.}
Tables~\ref{tab:pope-all-models} and~\ref{tab:chair} report discriminative
and generative hallucination results.
InVEST ranks first on 22 of the 30 POPE subset metrics
and second on 4 others.
For example, on the random subset, LLaVA-1.5-7B
improves from $88.50/87.33$ to $90.50/90.31$, while Qwen2.5-VL-3B improves
from $88.70/87.40$ to $91.93/91.51$.
InVEST also achieves higher three-split mean POPE F1 than HulluEdit and BRACS on all four LLaVA and Qwen backbones.
On CHAIR-512, InVEST achieves the lowest
CHAIR$_s$ and CHAIR$_i$ across all backbones, reducing LLaVA-1.5-7B from
$51.80/14.29$ to $47.00/12.28$ and Qwen2.5-VL-7B from $36.00/8.92$ to
$31.00/7.55$. 
Thus, the gains extend from binary existence judgments to long captions, where hallucinations accumulate during decoding. Results for 64 tokens and InstructBLIP are reported in Appendix~D.1.

\paragraph{General Multimodal Benchmarks.}
Table~\ref{tab:general-model-rows} shows that InVEST improves
faithfulness while largely preserving model utility.
Among the methods reported in the table, InVEST attains the best
MME, MM-Vet, and LLaVA-Bench-in-the-Wild scores across all four
backbones. It improves MME by $23.90$ points over
Vanilla on LLaVA-1.5-7B. On Qwen2.5-VL-7B, MM-Vet and
LLaVA-Bench rise from $45.06$ and $88.35$ to $59.28$ and
$93.40$, respectively.
InVEST also improves ScienceQA scores across all four backbones,
while matching or slightly outperforming Vanilla on TextVQA.
The gains are larger on open-ended, grounding-sensitive tasks
(LLaVA-Bench and MM-Vet) and smaller on option- or OCR-constrained
tasks (ScienceQA and TextVQA). This pattern is consistent with
the intended selectivity of InVEST's sample-specific,
evidence-confined intervention.
More comprehensive results are provided in Appendix~D.1.

\begin{figure}[!t]
    \centering
    \includegraphics[width=0.75\columnwidth]{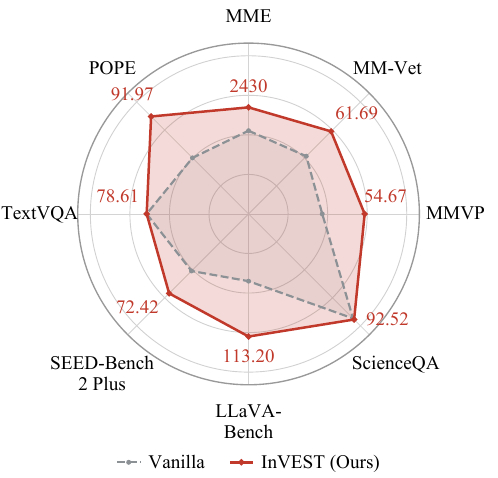}
    \caption{InVEST and vanilla on Qwen2.5-VL-32B-Instruct. Each axis is normalized to its own value range; annotated numbers denote InVEST's raw scores.}
    \label{fig:radar}
\end{figure}

\paragraph{Scalability to a Larger-Scale Backbone.}
To assess scalability, we apply InVEST to Qwen2.5-VL-32B-Instruct. As shown in Figure~\ref{fig:radar}, InVEST consistently improves the strong vanilla backbone across most metric suite, reaching $2430$ on MME, $61.69$ on MM-Vet, $54.67$ on MMVP, and $91.97$ on POPE. These results suggest that the targeted support-utilization failure extends beyond smaller backbones, while sample-specific evidence construction remains effective at scale without retraining or global direction recalibration.

\begin{table}[!t]
\centering
\small
\setlength{\tabcolsep}{4.2pt}
\begin{tabular}{lrrrr}
\toprule
Configuration & Perc. & Cogn. & MME & $\Delta$ \\
\midrule
\textbf{InVEST-PD (full)}
& \textbf{1518.4} & \textbf{372.9} & \textbf{1891.2} & -- \\
\midrule
InVEST-P
& 1513.4 & 372.9 & 1886.2 & $-5.0$ \\
w/ uniform visual weights
& 1510.3 & 370.7 & 1881.0 & $-10.3$ \\
w/o rank normalization
& 1513.4 & 365.4 & 1878.7 & $-12.5$ \\
w/o state repair (Vanilla)
& 1511.6 & 355.7 & 1867.3 & $-23.9$ \\
\bottomrule
\end{tabular}
\caption{Component ablation on MME with LLaVA-1.5-7B.
$\Delta$ is measured from full InVEST-PD.}
\label{tab:ablation}
\end{table}

\subsection{Ablation Studies}

Table~\ref{tab:ablation} evaluates the main design choices of InVEST on
the full MME benchmark ($2{,}374$ questions and $1{,}187$ complete pairs)
with LLaVA-1.5-7B. Full InVEST-PD improves the unsteered backbone by
$23.9$ points. Removing state repair reduces the method to Vanilla
performance, showing that support monitoring alone cannot alter the
model's predictions. Replacing query-conditioned visual weights with
uniform weights decreases MME by $10.3$ points, while leaving the
intervention frequency and update magnitude nearly unchanged. This
isolates the benefit of selecting instruction-relevant visual evidence
rather than applying stronger perturbations. Removing rank normalization
causes a $12.5$-point drop, although its bootstrap interval touches zero,
suggesting a stabilizing rather than indispensable role. Finally,
InVEST-P trails InVEST-PD by only $5.0$ points, indicating that prefill
steering captures most of the gain, while persistent decoding provides
additional improvement during generation. Hyperparameter analyses are
provided in Appendix~D.2.

\begin{figure}[t]
    \centering
    \includegraphics[width=0.96\columnwidth]{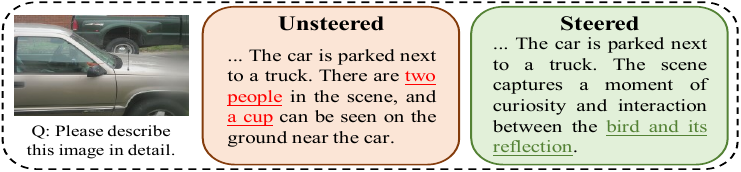}
    \caption{InVEST suppresses hallucinated objects and grounds the description in visible image evidence.}
    \label{fig:case_study}
\end{figure}

\begin{figure}[t]
    \centering
    \includegraphics[width=0.88\columnwidth]{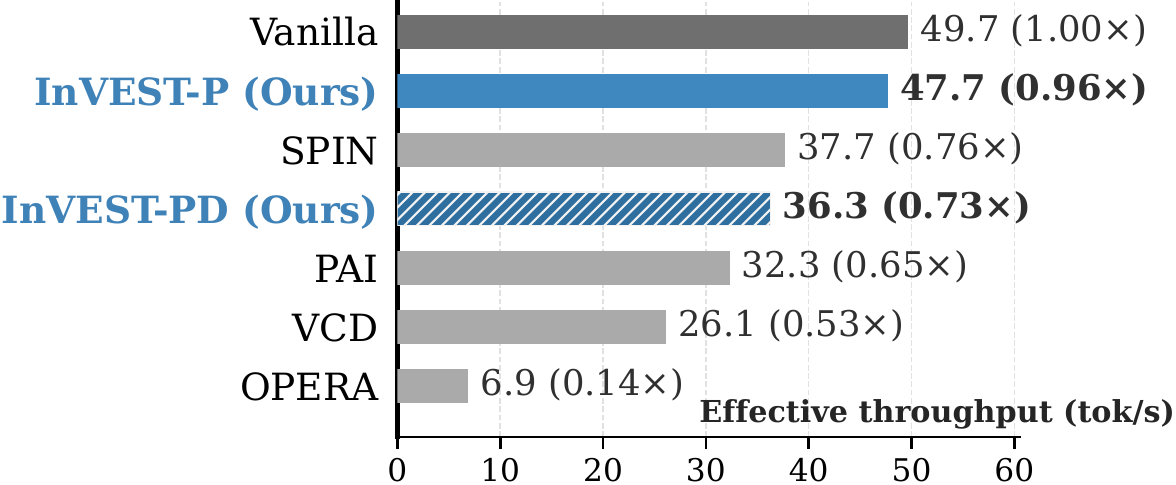}
    \caption{Effective decoding throughput on CHAIR-512 using LLaVA-1.5-7B on a single NVIDIA H100 GPU.}
    \label{fig:latency}
\end{figure}

\subsection{Additional Analysis}

\paragraph{Case Study.}

Figure~\ref{fig:case_study} illustrates the effect qualitatively. Prompted to describe the image in detail, the unsteered model hallucinates
objects absent from the scene---``two people'' and ``a cup on the
ground''---whereas \textbf{InVEST} suppresses these fabrications and
instead grounds its description in content actually present, correctly
attending to the bird and its reflection. This matches our mechanism:
by restoring instruction-relevant visual support, InVEST steers generation
back toward evidence the image genuinely provides.

\paragraph{Inference Latency.}

On the 512-token CHAIR setting, Figure~\ref{fig:latency} reports effective
decoding throughput on a single NVIDIA H100 GPU, normalized to Vanilla
($49.7$ tok/s). InVEST-P retains $96\%$ of the vanilla throughput at
$47.7$ tok/s, while InVEST-PD reaches $36.3$ tok/s ($0.73\times$), remaining
faster than PAI ($0.65\times$), contrastive-decoding VCD ($0.53\times$),
and search-based OPERA ($0.14\times$). Neither variant adds another
multimodal forward branch; InVEST-P preserves native cached decoding, whereas
InVEST-PD incurs moderate overhead from persistent monitoring and steering.

\section{Conclusion}
This work views visual hallucination as a failure of evidence utilization rather than evidence absence: relevant visual information may remain encoded in an LVLM even as the decision state fails to preserve and exploit it. Based on this insight, we introduce \textbf{InVEST}, which converts the internal geometry of each image--instruction pair into a sample-specific steering signal. InVEST monitors evidence support and applies bounded minimum-norm repair only when needed. Experiments across diverse architectures, scales, hallucination benchmarks, and general multimodal tasks demonstrate its effectiveness and efficiency. More broadly, InVEST advances endogenous steering through sample-specific evidence construction and adaptive intervention, providing a stronger basis for reliable training-free multimodal generation.

\section*{Acknowledgments}
This research is supported by National Natural Science Foundation of China (Grant No. 62495092, 62495090).

\bibliography{aaai2027}

\newpage

\appendix
\setcounter{secnumdepth}{2}

\twocolumn[
  \begin{center}
    {\LARGE\bfseries Appendix\par}
  \end{center}
  \vspace{2em}
]

\section{Reproducibility}

The experimental code and data supporting InVEST are available at \url{https://github.com/alexzdy/InVEST}.

\section{Algorithm Details}
\label{app:algorithm_details}

The main paper formulates InVEST as a \emph{construct--monitor--steer}
controller.  This section follows the same order and serves as the detailed
counterpart to the main method.  We first examine the empirical assumptions
behind the controller: which internal signal should define query-relevant
visual evidence, whether that signal can be grounded in the current image
states, and whether support deterioration provides a meaningful intervention
cue.  We then establish the local properties of the resulting geometry and
provide the exact inference procedures for the prefill-only (InVEST-P) and
persistent-decoding (InVEST-PD) policies.  Unless explicitly described as an
intervention replay, all preliminary analyses are read-only: they use a frozen
LVLM and one ordinary multimodal prefill, without changing model parameters or
hidden states.  Dataset annotations and outcome gradients are used only for
post-hoc evaluation and are never available to InVEST at inference time.

\subsection{More Preliminary Empirical Analysis}
\label{app:preliminary_analysis}

\paragraph{Design logic and discovery--confirmation protocol.}
The preliminary analyses follow the same construct--monitor--steer sequence
as the main paper.  We first test whether LM-head reads provide visual
coordinates that respond to the queried concept while remaining stable under
meaning-preserving reformulations.  We next test whether these coordinates
can be reconstructed from the current visual states and confined to their
span.  Finally, we examine whether the resulting support trajectory separates
correct from erroneous outcomes and whether direction alignment and selective
triggering matter under matched update budgets.  These studies evaluate the
controller's design assumptions; they are not additional benchmark
comparisons and do not use evaluation labels during inference.

We separate exploratory construction from confirmatory evaluation at the
image level.  The object-localization study uses a 500-image pilot and a
disjoint 500-image confirmation set for each LLaVA-1.5 scale.  The
same-image paired-query study uses 50 discovery images and 200 independent
confirmation images, with four queries per image; its post-hoc gradient audit
uses 12 and 50 image quartets, respectively.  The support-recovery statistic
is frozen on 140 MME image groups and evaluated after removing those groups
from the trajectory-analysis pool, leaving 365 discordant same-image pairs
for 7B and 322 for 13B.  This exclusion applies only to the read-only
support-recovery analysis; all benchmark scores reported in the main paper
and in this appendix use the complete official MME evaluation set.  The
matched-direction and repair-policy studies use 20
discovery image clusters and 59 confirmation clusters.  The confirmation set
contains 120 questions but only 59 distinct image hashes, so all uncertainty
estimates and tests use the image hash as the independent unit.  Bootstrap
95\% confidence intervals and paired tests are taken from the original
analyses, with Holm correction within each frozen comparison family.

For the object-localization diagnostic, let $a\in\mathbb{R}^{N_V}$ be a
normalized visual-coordinate read and let $m\in[0,1]^{N_V}$ be the queried
object mask mapped through the same image preprocessing to the visual-token
grid.  We measure
\begin{equation}
\begin{aligned}
\operatorname{Mass}(a,m)
&=
\sum_{j=1}^{N_V} a_jm_j,\\
\operatorname{Gain}_{\mathrm{mask}}
&=
\operatorname{Mass}(a_{\mathrm{obj}},m)
-
\operatorname{Mass}(a_{\mathrm{mean}},m).
\end{aligned}
\label{eq:app_mask_mass_gain}
\end{equation}
where $a_{\mathrm{obj}}$ uses the object-bearing instruction token only for
this post-hoc diagnostic, and $a_{\mathrm{mean}}$ averages the reads of all
instruction tokens.  Object masks and object-token identities are never used
by InVEST at inference time.

\begin{figure*}[t]
  \centering
  \includegraphics[width=\textwidth]{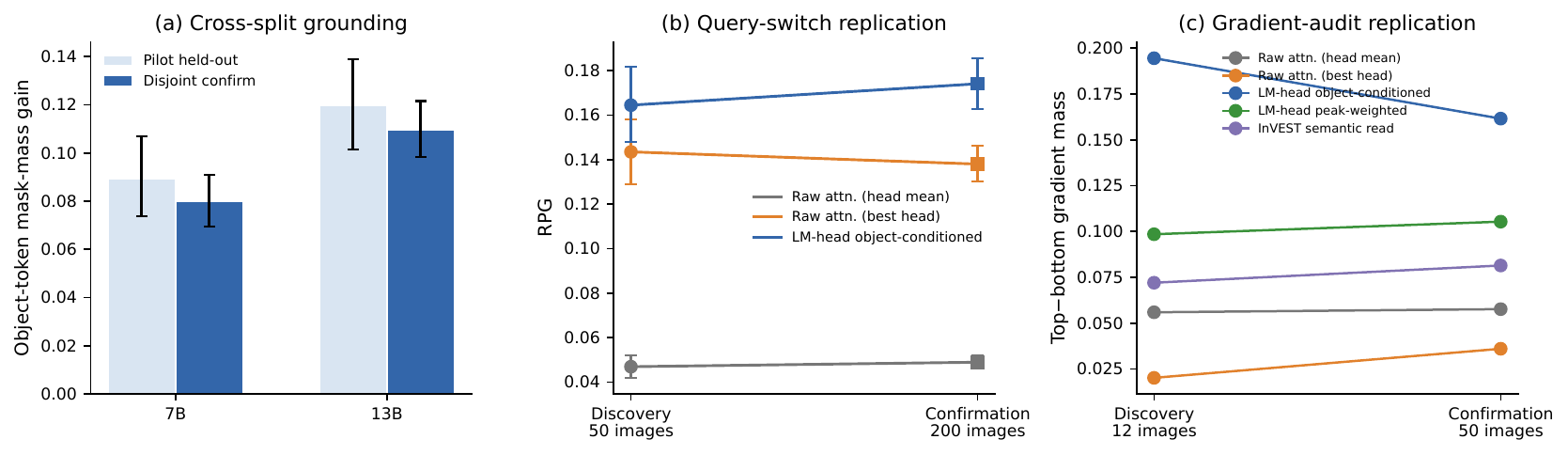}
  \caption{\textbf{Discovery--confirmation replication.}
  (a) The object-token LM-head read retains positive target-mask gain on a
  disjoint COCO-500 set for both LLaVA-1.5 scales.  (b) The relative
  query-switch gain is stable from 50 discovery to 200 confirmation images.
  (c) The ordering of outcome-gradient concentration signals is broadly
  preserved from the 12-image discovery audit to the independent 50-image
  audit.  Error bars are bootstrap 95\% confidence intervals where
  available.}
  \label{fig:app_prestudy_replication}
\end{figure*}

\paragraph{Diagnostic read variants.}
All diagnostic reads are normalized over visual coordinates before comparison.
``Raw attention, head mean'' averages the visual attention emitted from the
object-bearing instruction position over attention heads; ``Raw attention,
best head'' uses a single head selected post hoc and is included only as an
upper diagnostic reference.  ``Raw attention, target mean'' instead averages
over heads at the final prompt target position.  ``LM-head object conditional''
uses the LM-head posterior associated with the object-bearing instruction
token, whereas ``LM-head intrinsic'' aggregates instruction-token posteriors
using only their label-free internal concentration.  The ``LM-head
peak-weighted'' read in Figure~\ref{fig:app_prestudy_replication} uses the
frozen peak-lift rule
\begin{equation}
 c_i=\left[\max_j\pi_{ij}-\frac{1}{N_V}\right]_+,
 \qquad
 p_i^{\mathrm{PL}}=
 \frac{c_i}{\sum_h c_h},
\label{eq:app_peak_lift_diagnostic}
\end{equation}
and averages the token-wise LM-head posteriors with weights
$p_i^{\mathrm{PL}}$.  ``InVEST semantic read'' denotes the exact
double-centered, MAD-scaled instruction read used by the controller before
grounded reconstruction.  The object-conditioned variants are post-hoc probes;
only the label-free InVEST read is available to the deployed method.

\paragraph{Query-conditioned semantic reads.}
For each image, the paired-query protocol chooses two low-overlap objects
$A$ and $B$ and constructs canonical and paraphrased questions
$q_A,q_A',q_B,q_B'$.  For object $X\in\{A,B\}$ and question
$q$, let $M_X(q)=\operatorname{Mass}(a(q),m_X)$ denote the read probability
mass inside the corresponding object mask.  Let
$\operatorname{JSD}(q,q')$ denote the Jensen--Shannon divergence between the
two visual-coordinate reads.  We report
\begin{align}
\operatorname{QSG}
&=
\frac{1}{2}
\left[
M_A(q_A)-M_B(q_A)
+
M_B(q_B)-M_A(q_B)
\right],
\label{eq:app_qsg}
\\
\operatorname{RPG}
&=
\operatorname{JSD}_{\text{object switch}}
-
\operatorname{JSD}_{\text{paraphrase}},
\label{eq:app_rpg}
\\
\operatorname{PS}
&=
1-
\frac{
\operatorname{JSD}(q_A,q_A')+
\operatorname{JSD}(q_B,q_B')
}{2\log 2}.
\label{eq:app_ps}
\end{align}
A larger QSG means that the read moves toward the queried object mask while
moving away from the paired distractor mask.  A larger RPG indicates stronger
response to an object switch after subtracting surface-form drift, and a
larger PS indicates greater paraphrase stability.

\begin{table*}[t]
\centering
\small
\begin{tabular}{lrrrrr}
\toprule
Read & Object-switch JSD & Paraphrase JSD & RPG & PS & QSG \\
\midrule
Raw attention, head mean   & 0.0508 & 0.00193 & 0.0489 & 0.9972 & 0.0775 \\
Raw attention, best head   & 0.1692 & 0.03124 & 0.1380 & 0.9549 & 0.1484 \\
Raw attention, target mean & 0.0262 & 0.00224 & 0.0239 & 0.9968 & 0.0449 \\
LM-head object conditional & 0.1768 & 0.00267 & \textbf{0.1741} & 0.9962 & 0.0571 \\
LM-head intrinsic          & 0.0125 & 0.01747 & -0.0050 & 0.9748 & 0.0064 \\
\bottomrule
\end{tabular}
\caption{\textbf{Paired-query confirmation on 200 images and 800 queries.}
The inferential unit is the same-image query quartet.  ``Best head'' is a
post-hoc selected head and is included only as a diagnostic upper reference.}
\label{tab:app_query_confirmation}
\end{table*}

The object-conditional LM-head read reaches an RPG of 0.1741, compared with
0.0489 for head-averaged attention; the paired comparison has Holm-adjusted
$p=7.74\times10^{-34}$.  Its RPG is also 26.2\% above the post-hoc selected
head while retaining PS 0.9962 rather than 0.9549.  This result supports a
joint response--stability advantage rather than uniform dominance across
localization metrics: its QSG is lower than those of the raw head mean and the post-hoc
selected head.  The negative intrinsic RPG further
shows that posterior sharpness alone is not a reliable instruction-token
selector.

To check whether the selected coordinates are connected to the model's
outcome rather than only to object masks, we differentiate the unsteered
binary answer margin with respect to the anchor-layer visual states and
measure the gradient mass assigned to the top and bottom 10\% of each read.
On 50 independent image quartets, the object-conditional LM-head read obtains
a top-minus-bottom gradient mass of 0.1616 (95\% CI [0.1341,0.1886]).  Its
paired gains over the head-mean, post-hoc-head, and target-mean attention reads
are 0.1040, 0.1256, and 0.1019, respectively, with all Holm-adjusted
$p<1.1\times10^{-7}$.  This is an outcome-dependent post-hoc consistency
check; gradients are not used by the method and are not treated as causal
ground truth.

\paragraph{From query-specific coordinates to an evidence-contained direction.}
For paired questions, define the semantic direction gap
\begin{equation}
\Delta_{\mathrm{sem}}
=
\cos(d_A,d_A')
-
\frac{1}{2}
\left[
\cos(d_A,d_B)+\cos(d_A',d_B')
\right],
\label{eq:app_semantic_gap}
\end{equation}
and the off-span energy
\begin{equation}
\operatorname{OffSpan}(d)
=
\frac{\|(I-P_\ell)d\|_2^2}{\|d\|_2^2}.
\label{eq:app_offspan_energy}
\end{equation}
The LM-head coordinate read has a confirmation semantic gap of 0.1483,
compared with 0.0090 for raw attention.  Token-specific grounded
reconstruction increases the gap to 0.8576, while explicit span projection
reduces off-span energy from 0.8663 to $3.32\times10^{-6}$.  The final InVEST
direction remains numerically contained, with off-span energy
$3.27\times10^{-6}$.  Its smaller final semantic gap (0.0677) is expected:
the controller does not optimize this diagnostic directly, but combines a
stable radial projection with a deliberately small selective residual.

\begin{figure*}[t]
  \centering
  \includegraphics[width=0.93\textwidth]{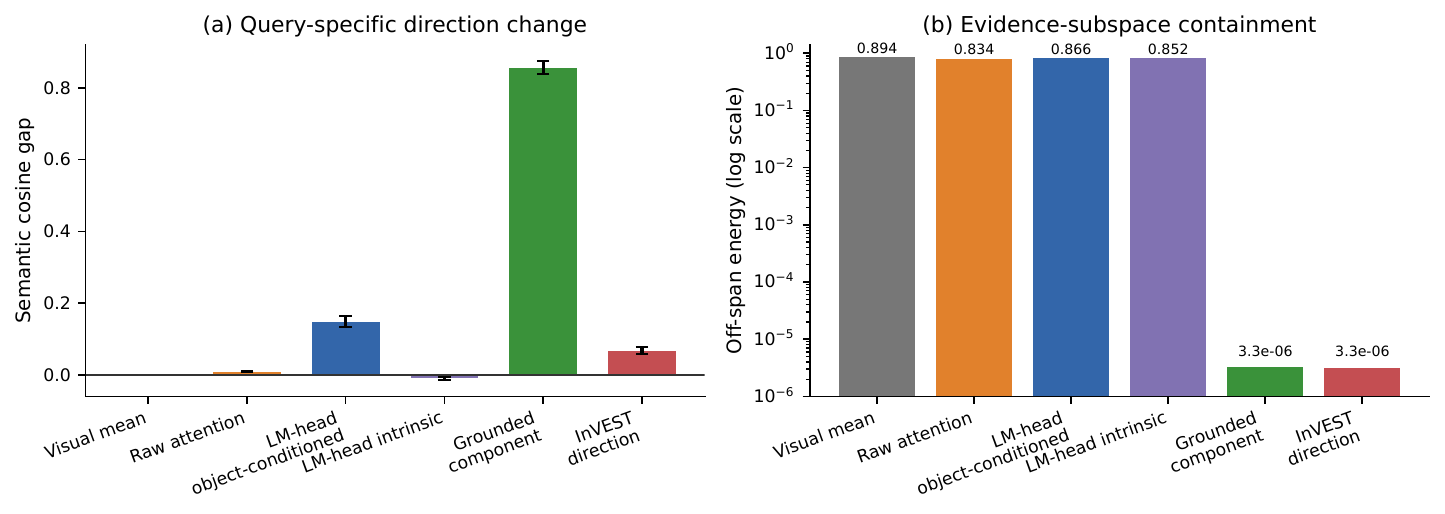}
  \caption{\textbf{Direction geometry in the original hidden space.}
  LM-head affinity supplies query-specific visual coordinates; weighted
  reconstruction maps them into image-realizable hidden directions; explicit
  projection confines the resulting direction to the current evidence span.
  InVEST is not claimed to maximize the semantic-gap diagnostic.}
  \label{fig:app_direction_geometry}
\end{figure*}

\paragraph{Support recovery across depth.}
Let $Q_\ell$ be the read-only evidence basis, $x_\ell$ the final prompt-state
position, and $\tau_\ell$ the prompt reference defined below.  The normalized
support and the discovery-frozen rebound statistic are
\begin{equation}
 z_\ell
 =
 \frac{\|Q_\ell^\top x_\ell\|_2}
 {\max(\tau_\ell,\epsilon)},
 \quad
 R
 =
 z_L-
 \frac{1}{|\mathcal F|}
 \sum_{\ell\in\mathcal F}z_\ell,
\label{eq:app_rebound_statistic}
\end{equation}
where
$\mathcal F=\{\lceil3L/8\rceil,\ldots,\lfloor7L/8\rfloor\}$ is fixed
before confirmation.  On held-out same-image pairs for which the frozen
model answers one question correctly and its mate incorrectly, the
correct-minus-error rebound is +0.02323 for 7B (95\% CI
[0.01686,0.02963], Holm $p=5.55\times10^{-14}$) and +0.01679 for 13B
(95\% CI [0.00982,0.02396], Holm $p=2.96\times10^{-5}$).

\begin{figure*}[t]
  \centering
  \includegraphics[width=0.92\textwidth]{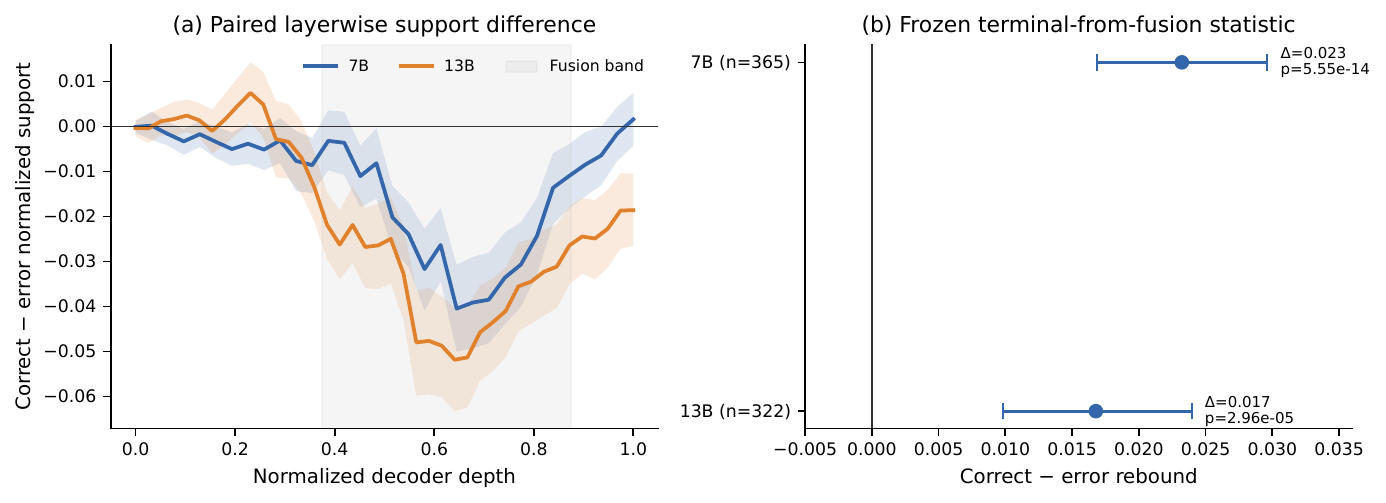}
  \caption{\textbf{Held-out evidence-support recovery.}
  Correct examples do not maintain uniformly larger support at every layer.
  Instead, they recover more strongly from the fusion-region valley toward
  the final layer, under the same statistic frozen before confirmation.}
  \label{fig:app_support_rebound}
\end{figure*}

The corresponding projection-cosine rebound is not confirmed for either
scale (7B: 0.00050, Holm $p=0.093$; 13B: -0.00748, Holm $p=0.104$).  The
supported observation is therefore specific to the radial projection norm.
Rebound is an outcome-associated trajectory statistic, not a sufficient
condition for correctness and not a standalone hallucination detector.

\paragraph{Matched-budget direction and repair checks.}
To isolate direction from magnitude, we replay the same prompt-derived
trigger schedule and the same requested per-layer norms along five
alternatives.  All active confirmation policies have mean cumulative norm
approximately 1.7403, with maximum relative budget mismatch
$9.56\times10^{-8}$.  Layer observations are taken immediately before the
current layer's replayed update and therefore measure support carried over
from earlier interventions.  The reported \emph{late shift} is the mean of
this pre-update cumulative support change over the final quarter of monitored
decoder layers, relative to the unmodified trajectory.  As summarized in
Table~\ref{tab:app_mechanism_checks}, the InVEST normal and the
same-image paired-question axis yield large late support shifts, whereas a
random in-span direction, an in-span tangent, and an off-span direction do
not.  InVEST-minus-random, minus-tangent, and minus-off-span gaps are 0.4345,
0.5137, and 0.5123, each positive for all 59 clusters with Holm
$p=3.59\times10^{-11}$.  The 0.00773 gap over the paired-question axis is
not significant after correction ($p=0.0759$); we therefore claim that
normal alignment matters, not that the current-question normal dominates
all semantically related normals.

\begin{table*}[t]
\centering
\small
\begin{tabular}{llrrr}
\toprule
Study & Condition & Primary quantity & 95\% CI & Auxiliary cost \\
\midrule
Direction replay & InVEST normal          & 0.5099 late shift & [0.4668,0.5555] & 1.7403 norm \\
Direction replay & Paired-question axis   & 0.5022 late shift & [0.4585,0.5491] & 1.7403 norm \\
Direction replay & Random evidence span   & 0.0754 late shift & [0.0616,0.0893] & 1.7403 norm \\
Direction replay & Evidence-span tangent  & -0.0038 late shift& [-0.0163,0.0082]& 1.7403 norm \\
Direction replay & Off-span direction     & -0.0024 late shift& [-0.0102,0.0059]& 1.7403 norm \\
\midrule
Repair policy & Bounded partial + increase        & -- & -- & 1.6536 / 16.81 layers \\
Repair policy & Bounded partial + every violation & -- & -- & 2.5473 / 26.10 layers \\
Repair policy & Uncapped deficit + increase       & -- & -- & 14.8418 / 13.00 layers \\
Repair policy & Uncapped deficit + all violations & -- & -- & 15.7404 / 20.72 layers \\
\bottomrule
\end{tabular}
\caption{\textbf{Matched-budget mechanism and conditional repair checks.}
The direction replay uses a common mean norm budget.  Repair cost is the sum
of layer-wise update norms, not the norm of a final composite displacement.}
\label{tab:app_mechanism_checks}
\end{table*}

Conditional on applying a repair, the increase trigger reduces the injected
norm by 0.8937, or 35.1\%, relative to intervening at every violated layer
(95\% CI [-0.9360,-0.8491], $p=1.20\times10^{-11}$), and removes 9.29 active
layers on average.  The uncapped alternatives require approximately
$9\times$ the norm of bounded partial repair without changing the active
policy's first-token argmax on this confirmation set.  The no-repair control has zero intervention cost by construction and is
therefore outside the conditional efficiency comparison among active repair
policies.  This replay isolates direction-dependent support carryover and the
cost of alternative repair schedules; it is not intended to establish an
end-task accuracy advantage over the unmodified model.

\paragraph{Empirical scope.}
Together, these studies support a bounded chain: token-conditioned LM-head
semantics retain query-responsive visual coordinates; grounded
reconstruction and span projection convert them into image-realizable,
evidence-contained directions; correct outcomes exhibit stronger late radial
support recovery; and, at matched update budgets, alignment with the support
normal determines support carryover more strongly than span membership alone.
They do not establish that LM-head affinity is a calibrated grounding
probability, that posterior sharpness is a universal token-importance score,
that recovery is sufficient for correctness, that InVEST's normal beats the
paired semantic axis, or that the local mechanism replay alone proves an
accuracy gain.

\subsection{Theoretical Proofs}
\label{app:theoretical_proofs}

We now state the local properties used by the controller.  The results apply
to quantities computed from a fixed image--instruction pair.  They do not
assume labels or an external calibration set.  We first establish that the
weighted reconstruction is well posed, then characterize the evidence
operator and its rank normalization, and finally prove local support
monotonicity and the minimum-norm repair result.

\paragraph{Notation and numerical conventions.}
Let $V_{\ell_a}\in\mathbb{R}^{N_V\times d}$ be the visual-state matrix at
the anchor layer and let $\widetilde u_{\ell_a i}\in\mathbb{R}^{d}$ be the
centered instruction component associated with token $q_i$.  The semantic
readout is
\begin{equation}
S_{ij}^{(\ell_a)}
=
w_{q_i}^{\top}\mathcal N(v_{\ell_a j}),
\label{eq:app_semantic_readout}
\end{equation}
where $w_{q_i}$ is the corresponding row of the frozen LM head and
$\mathcal N$ is the model's final normalization.  The posterior satisfies
$\pi_{ij}\geq0$ and $\sum_j\pi_{ij}=1$.  We assume $\lambda>0$ and
$\epsilon>0$.

At monitored layer $\ell$, define
\begin{equation}
E_\ell=V_\ell^\top A,
\quad
Q_\ell=\operatorname{orth}(E_\ell),
\quad
P_\ell=Q_\ell Q_\ell^\top,
\label{eq:app_evidence_geometry}
\end{equation}
where the columns of $Q_\ell$ form an orthonormal basis of
$\mathcal E_\ell=\operatorname{Range}(E_\ell)$.  A numerically zero evidence
column contributes no selective modulation.  If all selective scores vanish,
the implementation sets the modulation coefficient to zero and uses the
radial projector $P_\ell$.  If the current state has zero evidence
projection, a deterministic unit vector in $\mathcal E_\ell$ is used as a
fallback; this case is covered explicitly below.

\paragraph{Proposition 1: unique grounded ridge reconstruction.}
Given visual posterior $\pi_i$, define
\begin{equation}
\Omega_i
=
\operatorname{Diag}
\left((N_V\pi_i+\epsilon)^{-1}\right).
\label{eq:app_ridge_weight}
\end{equation}
For
\begin{equation}
a_i^\star
=
\arg\min_{a\in\mathbb{R}^{N_V}}
\left\|V_{\ell_a}^\top a-\widetilde u_{\ell_a i}\right\|_2^2
+
\lambda a^\top\Omega_i a,
\label{eq:app_ridge_problem}
\end{equation}
the objective is strictly convex and has the unique solution
\begin{equation}
a_i^\star
=
\left(V_{\ell_a}V_{\ell_a}^\top+\lambda\Omega_i\right)^{-1}
V_{\ell_a}\widetilde u_{\ell_a i}.
\label{eq:app_ridge_solution}
\end{equation}

\emph{Proof.}
Every diagonal entry of $\Omega_i$ is strictly positive.  The gradient and
Hessian are
\begin{align}
\nabla_a f_i(a)
&=
2V_{\ell_a}
\left(V_{\ell_a}^\top a-\widetilde u_{\ell_a i}\right)
+2\lambda\Omega_i a,
\\
\nabla_a^2 f_i(a)
&=
2\left(V_{\ell_a}V_{\ell_a}^\top+\lambda\Omega_i\right).
\end{align}
For every nonzero $z\in\mathbb{R}^{N_V}$,
\begin{equation}
z^\top
\left(V_{\ell_a}V_{\ell_a}^\top+\lambda\Omega_i\right)z
=
\|V_{\ell_a}^\top z\|_2^2+
\lambda z^\top\Omega_i z
>0.
\end{equation}
The Hessian is therefore positive definite even when $V_{\ell_a}$ is rank
deficient.  Setting the gradient to zero gives the stated linear system, and
strict convexity makes its stationary point the unique global minimizer.

\paragraph{Corollary 1: stability and semantic weighting.}
Let
$\mu_i=\lambda_{\min}(\Omega_i)>0$.  For two centered
instruction components $u,u'$, the corresponding solutions satisfy
\begin{equation}
\|a_i^\star(u)-a_i^\star(u')\|_2
\leq
\frac{\|V_{\ell_a}\|_2}{\lambda\mu_i}
\|u-u'\|_2.
\label{eq:app_ridge_stability}
\end{equation}
Moreover,
\begin{equation}
\lambda a^\top\Omega_i a
=
\lambda\sum_{j=1}^{N_V}
\frac{a_j^2}{N_V\pi_{ij}+\epsilon}.
\label{eq:app_semantic_penalty}
\end{equation}
Thus a visual coordinate receiving larger posterior mass is penalized less,
while the positive diagonal floor preserves uniqueness.

\emph{Proof.}
Let $H_i=V_{\ell_a}V_{\ell_a}^\top+\lambda\Omega_i$.  Proposition 1 gives
$a_i^\star(u)-a_i^\star(u')=H_i^{-1}V_{\ell_a}(u-u')$.  Since
$H_i\succeq\lambda\mu_i I$,
$\|H_i^{-1}\|_2\leq 1/(\lambda\mu_i)$, which proves
Equation~\eqref{eq:app_ridge_stability}.  Equation~\eqref{eq:app_semantic_penalty}
follows by expanding the diagonal quadratic form.

\paragraph{Proposition 2: basis invariance.}
Let $Q_\ell$ and $\widetilde Q_\ell$ be any two orthonormal bases of the same
evidence subspace.  Then
\begin{equation}
Q_\ell Q_\ell^\top
=
\widetilde Q_\ell\widetilde Q_\ell^\top,
\quad
\|Q_\ell^\top x\|_2
=
\|\widetilde Q_\ell^\top x\|_2
\quad\forall x.
\label{eq:app_basis_invariance}
\end{equation}
Consequently, the projector, support score, prompt reference, and support
deficit are unaffected by sign changes or orthogonal rotations introduced by
SVD or QR factorization.

\emph{Proof.}
There exists an orthogonal matrix $R$ such that
$\widetilde Q_\ell=Q_\ell R$.  Substitution and $RR^\top=I$ yield both
identities.

\paragraph{Proposition 3: positive-semidefinite evidence-span operator.}
For each nonzero evidence component $e_{\ell i}$, define
\begin{equation}
c_{\ell i}
=
\frac{P_\ell e_{\ell i}}{\|P_\ell e_{\ell i}\|_2}.
\end{equation}
Let $\omega_{t,\ell i}\geq0$, $\sum_i\omega_{t,\ell i}=1$, and
\begin{align}
F_{t,\ell}
&=
\sum_i\omega_{t,\ell i}c_{\ell i}c_{\ell i}^\top,
\label{eq:app_evidence_frame}
\\
M_{t,\ell}
&=
(1-\beta_{t,\ell})P_\ell+\beta_{t,\ell}F_{t,\ell},
\quad 0\leq\beta_{t,\ell}<1.
\label{eq:app_combined_operator}
\end{align}
Then $F_{t,\ell}$ and $M_{t,\ell}$ are symmetric positive semidefinite,
\begin{equation}
\operatorname{Range}(M_{t,\ell})\subseteq\mathcal E_\ell,
\quad
\|M_{t,\ell}\|_2\leq1.
\label{eq:app_operator_properties}
\end{equation}
Whenever $M_{t,\ell}x\neq0$,
\begin{equation}
n_{t,\ell}
=
\frac{M_{t,\ell}x}{\|M_{t,\ell}x\|_2}
\in\mathcal E_\ell,
\quad
\|n_{t,\ell}\|_2=1.
\label{eq:app_contained_direction}
\end{equation}

\emph{Proof.}
For arbitrary $z$,
$z^\top F_{t,\ell}z=\sum_i\omega_{t,\ell i}(c_{\ell i}^\top z)^2\geq0$,
and $z^\top P_\ell z=\|Q_\ell^\top z\|_2^2\geq0$.  Their convex combination
is therefore positive semidefinite.  Since every $c_{\ell i}$ and every
$P_\ell z$ lie in $\mathcal E_\ell$, both terms in $M_{t,\ell}z$ lie in the
same subspace.  Finally, each rank-one matrix
$c_{\ell i}c_{\ell i}^\top$ has spectral norm one, so
$\|F_{t,\ell}\|_2\leq\sum_i\omega_{t,\ell i}=1$; together with
$\|P_\ell\|_2=1$, this gives the norm bound.

\paragraph{Corollary 2: rank-normalized selective budget.}
Let $r_\ell=\operatorname{rank}(Q_\ell)$ and set
$\beta_{t,\ell}=\overline\beta_{t,\ell}/\sqrt{r_\ell}$ with
$0\leq\overline\beta_{t,\ell}\leq\alpha^2$.  Since
$\operatorname{rank}(F_{t,\ell})\leq r_\ell$ and
$\|F_{t,\ell}\|_2\leq1$,
\begin{equation}
\|\beta_{t,\ell}F_{t,\ell}\|_F
\leq
\beta_{t,\ell}\sqrt{r_\ell}
=
\overline\beta_{t,\ell}
\leq
\alpha^2.
\label{eq:app_rank_budget}
\end{equation}
Thus the Frobenius budget of the selective residual does not grow with the
numerical evidence rank.  In the reference configuration, $\alpha=0.15$, so
$\beta_{t,\ell}\leq 0.0225<1$ as required above.

\paragraph{Lemma 1: radial support gradient.}
For
$s_\ell(x)=\|Q_\ell^\top x\|_2=\|P_\ell x\|_2$ and
$s_\ell(x)>0$,
\begin{equation}
\nabla_x s_\ell(x)
=
\frac{P_\ell x}{\|P_\ell x\|_2}.
\label{eq:app_support_gradient}
\end{equation}
Hence the $\beta_{t,\ell}=0$ direction is the unit steepest-ascent direction
of the local radial support.  The selective term changes the direction only
inside $\mathcal E_\ell$.

\emph{Proof.}
Differentiate
$s_\ell(x)=\sqrt{x^\top P_\ell x}$ using
$P_\ell=P_\ell^\top=P_\ell^2$.

\paragraph{Proposition 4: local support cannot decrease after repair.}
When $M_{t,\ell}x_{t,\ell}\neq0$, use
Equation~\eqref{eq:app_contained_direction}.  When it is zero, choose any
deterministic unit fallback $n_{t,\ell}\in\mathcal E_\ell$.  For any
$\rho\geq0$, define
$x_{t,\ell}^{+}=x_{t,\ell}+\rho n_{t,\ell}$.  Then
\begin{equation}
s_\ell(x_{t,\ell}^{+})
\geq
s_\ell(x_{t,\ell}),
\label{eq:app_support_monotonicity}
\end{equation}
and therefore, for any fixed reference $\tau_{t,\ell}$,
\begin{equation}
[\tau_{t,\ell}-s_\ell(x_{t,\ell}^{+})]_+
\leq
[\tau_{t,\ell}-s_\ell(x_{t,\ell})]_+.
\label{eq:app_deficit_nonincrease}
\end{equation}

\emph{Proof.}
In the non-degenerate case, Proposition 3 gives
$P_\ell n_{t,\ell}=n_{t,\ell}$, and
\begin{equation}
\begin{aligned}
s_\ell(x_{t,\ell}^{+})^2
&=
\|P_\ell x_{t,\ell}+\rho n_{t,\ell}\|_2^2
\\
&=
s_\ell(x_{t,\ell})^2
+
2\rho
\frac{x_{t,\ell}^\top M_{t,\ell}x_{t,\ell}}
{\|M_{t,\ell}x_{t,\ell}\|_2}
+
\rho^2.
\end{aligned}
\label{eq:app_support_increment}
\end{equation}
The middle term is nonnegative because $M_{t,\ell}\succeq0$.

For the fallback case, $M_{t,\ell}\succeq(1-\beta_{t,\ell})P_\ell$ and
$1-\beta_{t,\ell}>0$.  If $M_{t,\ell}x_{t,\ell}=0$, then
$0=x_{t,\ell}^\top M_{t,\ell}x_{t,\ell}\geq
(1-\beta_{t,\ell})\|P_\ell x_{t,\ell}\|_2^2$, so
$P_\ell x_{t,\ell}=0$.  Since the fallback is a unit vector in the subspace,
$s_\ell(x_{t,\ell}^{+})=\rho\geq0=s_\ell(x_{t,\ell})$.  The deficit result
follows because ${[\tau-s]}_+$ is non-increasing in $s$.

This is a local statement at the intervened layer before subsequent
Transformer blocks are applied.  It does not assert that the internal support
proxy is semantically correct or that one bounded step necessarily reaches
the prompt reference.

\paragraph{Proposition 5: unique minimum-norm directional repair.}
Let $\|n_{t,\ell}\|_2=1$ and $\rho_{t,\ell}\geq0$.  Consider
\begin{equation}
\begin{aligned}
\min_{\delta_{t,\ell}}
\quad&
\frac{1}{2}\|\delta_{t,\ell}\|_2^2
\\
\mathrm{s.t.}\quad&
n_{t,\ell}^\top\delta_{t,\ell}
\geq
\rho_{t,\ell}.
\end{aligned}
\label{eq:app_minimum_norm_problem}
\end{equation}
The unique solution is
\begin{equation}
\delta_{t,\ell}^\star
=
\rho_{t,\ell}n_{t,\ell}.
\label{eq:app_minimum_norm_solution}
\end{equation}

\emph{Proof.}
The Lagrangian is
\begin{equation}
\mathcal L(\delta,\mu)
=
\frac{1}{2}\|\delta\|_2^2
+
\mu(\rho_{t,\ell}-n_{t,\ell}^\top\delta),
\quad \mu\geq0.
\end{equation}
Stationarity gives $\delta=\mu n_{t,\ell}$.  If $\rho_{t,\ell}>0$, the
constraint is active at the optimum; otherwise the norm can be reduced while
remaining feasible.  Complementary slackness therefore yields
$\mu\|n_{t,\ell}\|_2^2=\rho_{t,\ell}$, and hence
$\mu=\rho_{t,\ell}$.  For $\rho_{t,\ell}=0$, the same expression gives the
unique zero update.  Strict convexity of the objective establishes
uniqueness.  Equivalently, every feasible $\delta$ satisfies
$\rho_{t,\ell}\leq n_{t,\ell}^\top\delta\leq\|\delta\|_2$, while
$\rho_{t,\ell}n_{t,\ell}$ attains this lower bound.

\paragraph{Corollary 3: bounded, contained, support-nondecreasing update.}
For the prefill policy, InVEST requests
\begin{equation}
\rho_{t,\ell}
=
I_{t,\ell}
\min(\alpha\nu_{t,\ell},\Delta_{\max}),
\quad
I_{t,\ell}\in\{0,1\}.
\label{eq:app_bounded_progress}
\end{equation}
The update satisfies
\begin{equation}
\delta_{t,\ell}^\star\in\mathcal E_\ell,
\quad
\|\delta_{t,\ell}^\star\|_2
=
\rho_{t,\ell}
\leq
\Delta_{\max},
\label{eq:app_bounded_contained}
\end{equation}
and cannot decrease $s_\ell$.  An inactive trigger gives the unique zero
update.  If $K$ prefill repairs are activated, then
$\sum_{k=1}^{K}\|\delta_k^\star\|_2\leq K\Delta_{\max}$.  For InVEST-PD,
Equation~\eqref{eq:app_decode_budget} additionally guarantees
\begin{equation}
\|\delta_{t,\ell}^\star\|_2
\leq
\Delta_{\max}\sqrt{\alpha},
\quad
\sum_{\ell\in\mathcal F_0}
\|\delta_{t,\ell}^\star\|_2
\leq
\Delta_{\max},
\label{eq:app_pd_local_budgets}
\end{equation}
and
\begin{equation}
\sum_{j=1}^{t}
\sum_{\ell\in\mathcal F_0}
\|\delta_{j,\ell}^\star\|_2
\leq
\Delta_{\max}(1+\log t).
\label{eq:app_pd_sequence_budget}
\end{equation}
These are bounds on injected updates, not a global Lipschitz bound on the
downstream nonlinear decoder.

\paragraph{Scope of the guarantees.}
The results establish well-posed reconstruction, basis invariance,
evidence-span containment, a rank-independent selective budget, local support
monotonicity, and exact minimum-norm satisfaction of the directional
half-space.  They intentionally do not equate internal support with semantic
correctness and do not claim an exact Euclidean projection onto the nonlinear
set $\{x:\|Q_\ell^\top x\|_2\geq\tau_\ell\}$.  InVEST instead uses the
support trajectory as an event signal and requests a bounded amount of
progress along an image-supported direction.

\subsection{More Details and Pseudocode}
\label{app:more_algorithm_details}

\paragraph{Execution overview and layer policy.}
InVEST distinguishes the layers that are \emph{monitored} from those that are
actually \emph{steered}.  During the multimodal prefill, the family-specific
adapter exposes an ordered set of valid decoder layers
$\mathcal L_{\mathrm{pre}}=(\ell_1,\ldots,\ell_M)$ for which the expanded
visual span, instruction positions, and decision state can all be resolved.
The reported configuration monitors every valid decoder layer; no layer subset
is selected from benchmark performance.  The first member
$\ell_a=\ell_1$ is the anchor layer, where the visual-coordinate matrix $A$
is constructed once.  At each subsequent layer, InVEST rebuilds the
layer-local evidence geometry from the current visual states and applies the
deficit-increase trigger.  Hence the prompt-active set
$\mathcal A_0\subseteq\mathcal L_{\mathrm{pre}}$ is determined by the current
sample rather than by a fixed intervention depth.

InVEST-P stops steering after this prefill.  InVEST-PD further compresses
$\mathcal A_0$ into one terminal frontier per maximal contiguous support-loss
episode.  Here $\operatorname{succ}_{\mathcal L_{\mathrm{pre}}}(\ell)$
denotes the next monitored layer after $\ell$ in the ordered set
$\mathcal L_{\mathrm{pre}}$.  For the terminal monitored layer, we define
$\operatorname{succ}_{\mathcal L_{\mathrm{pre}}}(\ell_M)=\bot$, where
$\bot\notin\mathcal A_0$; hence a terminal active episode is retained in
$\mathcal F_0$.  Adjacent active layers usually describe the same worsening
episode; retaining its terminal layer captures the accumulated
deficit while avoiding redundant token-wise hooks.  If no prefill layer is
active, the persistent policy reduces exactly to native KV-cached decoding.

\paragraph{Prompt layout, semantic readout, and anchor construction.}
The reference implementation identifies visual positions after multimodal
prompt expansion.  For a single image placeholder, the expanded visual-token
count is recovered from the difference between expanded and raw sequence
lengths.  Instruction positions are the post-image text tokens, excluding the
final prompt position whose state produces the first response logits; if no
post-image positions are available, all non-image text positions are used as
a conservative fallback.  The current implementation processes one sample at
a time, while all quantities below are defined per sample.

At the anchor layer $\ell_a$, Equation~\eqref{eq:app_semantic_readout} is
evaluated for every instruction--visual pair.  Shared instruction and
visual-position offsets are removed by double centering:
\begin{equation}
\begin{aligned}
\widetilde S_{ij}
={}&S_{ij}
-\frac{1}{N_V}\sum_{k=1}^{N_V}S_{ik}
-\frac{1}{N_Q}\sum_{h=1}^{N_Q}S_{hj}\\
&+\frac{1}{N_QN_V}
\sum_{h=1}^{N_Q}\sum_{k=1}^{N_V}S_{hk}.
\end{aligned}
\label{eq:app_double_centering}
\end{equation}
For row $i$, the median absolute deviation is
\begin{equation}
\operatorname{MAD}(\widetilde S_{i:})
=
\operatorname{median}_{j}
\left|
\widetilde S_{ij}
-
\operatorname{median}_{k}\widetilde S_{ik}
\right|.
\label{eq:app_mad_definition}
\end{equation}
We use the Gaussian-consistent robust scale
\begin{equation}
\sigma_i
=
\max\!\left\{
1.4826\,\operatorname{MAD}(\widetilde S_{i:}),
\epsilon
\right\},
\label{eq:app_robust_scale}
\end{equation}
where $1.4826\approx1/\Phi^{-1}(3/4)$.  This scale acts as a
row-wise softmax temperature: it makes affinity rows comparable across
instruction tokens and limits the influence of a few extreme visual
coordinates.  It is fixed, requires no distributional assumption at
inference time, and yields a uniform posterior when a row is numerically
constant.  The token-specific posterior is then
\begin{equation}
\pi_{ij}
=
\frac{\exp(\widetilde S_{ij}/\sigma_i)}
{\sum_{k=1}^{N_V}\exp(\widetilde S_{ik}/\sigma_i)}.
\label{eq:app_visual_posterior}
\end{equation}

The instruction states are unit-normalized and centered across components:
\begin{equation}
\widetilde u_{\ell_a i}
=
\frac{u_{\ell_a i}}
{\max(\|u_{\ell_a i}\|_2,\epsilon)}
-
\frac{1}{N_Q}
\sum_{h=1}^{N_Q}
\frac{u_{\ell_a h}}
{\max(\|u_{\ell_a h}\|_2,\epsilon)}.
\label{eq:app_centered_instruction}
\end{equation}
The ridge coefficient is scaled to the current visual-state magnitude:
\begin{equation}
\lambda
=
10^{-3}\,
\operatorname{mean}
\!\left[
\operatorname{diag}
\!\left(V_{\ell_a}V_{\ell_a}^{\top}\right)
\right].
\label{eq:app_ridge_scale_algorithm}
\end{equation}
Solving Equation~\eqref{eq:app_ridge_problem} for every instruction component
forms $A=[a_1^\star,\ldots,a_{N_Q}^\star]$.  This matrix is cached and reused
across decoder depth and, for InVEST-PD, across generated tokens.

\paragraph{Layer-local geometry and selective direction.}
For every $\ell\in\mathcal L_{\mathrm{pre}}$, InVEST constructs
$E_\ell=V_\ell^\top A$ and obtains $Q_\ell$ by numerical-rank SVD, with
reduced QR as a fallback.  The implementation stores $Q_\ell$ and evaluates
$P_\ell x$ as $Q_\ell(Q_\ell^\top x)$; a dense $d\times d$ projector is
never materialized.

For component $e_{\ell i}$, let
$c_{\ell i}=P_\ell e_{\ell i}/\|P_\ell e_{\ell i}\|_2$.  Its reconstruction
reliability and relevance to the current decision state are
\begin{align}
 g_{\ell i}
 &=
 \left[
 \frac{(c_{\ell i}^{\top}\widehat u_{\ell i})^2-\gamma_V}
 {1-\gamma_V}
 \right]_+,
 &
 \gamma_V&=\frac{\min(N_V,d-1)}{d},
 \label{eq:app_component_reliability}\\
 h_{t,\ell i}
 &=
 \left[
 \frac{(c_{\ell i}^{\top}\widehat x_{t,\ell})^2-\gamma_x}
 {1-\gamma_x}
 \right]_+,
 &
 \gamma_x&=\frac{1}{d},
 \label{eq:app_component_relevance}
\end{align}
where hats denote unit normalization.  The two offsets serve different
roles: $\gamma_x=1/d$ is the isotropic single-direction baseline, whereas
$\gamma_V=\min(N_V,d-1)/d$ provides a conservative rank-aware threshold
for grounded reliability.

The component weights are
\begin{equation}
\widetilde\omega_{t,\ell i}
=
\sqrt{g_{\ell i}h_{t,\ell i}},
\quad
\omega_{t,\ell i}
=
\frac{\widetilde\omega_{t,\ell i}}
{\sum_j\widetilde\omega_{t,\ell j}}.
\label{eq:app_component_weights}
\end{equation}
If all products vanish, uniform weights are used but the selective
coefficient is set to zero, so the direction falls back to the radial
projection.  Otherwise, for $m_\ell$ valid components, we compute the weight
concentration and aggregate confidence as
\begin{equation}
\begin{aligned}
\kappa_{t,\ell}
&=
1-
\frac{H(\omega_{t,\ell})}{\log m_\ell},\\
\chi_{t,\ell}
&=
\left[
\left(\sum_i\omega_{t,\ell i}g_{\ell i}\right)
\left(\sum_i\omega_{t,\ell i}h_{t,\ell i}\right)
\right]^{1/2}.
\end{aligned}
\label{eq:app_selective_confidence}
\end{equation}
The pre-rank and realized modulation coefficients are then
\begin{equation}
\begin{aligned}
\overline\beta_{t,\ell}
&=
\operatorname{clip}
\!\left(
\alpha^2\kappa_{t,\ell}\chi_{t,\ell},
0,
\alpha^2
\right),\\
\beta_{t,\ell}
&=
\frac{\overline\beta_{t,\ell}}{\sqrt{r_\ell}},
\qquad
r_\ell=\operatorname{rank}(Q_\ell).
\end{aligned}
\label{eq:app_beta_normalization}
\end{equation}
Equations~\eqref{eq:app_evidence_frame}--\eqref{eq:app_contained_direction}
then yield the unit steering direction.  During the multimodal prefill, these
quantities are evaluated at $t=0$.  In InVEST-PD, the resulting selective
operator $M_{0,\ell}$ is retained implicitly through $Q_\ell$, the contained
frame, its component weights, and $\beta_{0,\ell}$ at each frontier layer,
while the current state is used to recompute
$n_{t,\ell}^{\mathrm{PD}}=\operatorname{normalize}(M_{0,\ell}x_{t,\ell})$
during continuation.  Thus, the current state's support and decision
relevance are reevaluated token-wise through the cached operator, while the
semantic affinities, ridge coordinates, and prefill-derived operator are not
recomputed.  The operator is never materialized as a dense $d\times d$
matrix.  Before caching, every frame column is reprojected through
$Q_\ell$, eliminating numerical off-span leakage.

\paragraph{Prompt-calibrated monitoring and prefill repair.}
The layer-specific prompt reference is
\begin{equation}
\tau_\ell
=
\operatorname{Quantile}_{q_\tau}
\!\left(
\left\{
\|Q_\ell^\top u_{\ell i}\|_2
\right\}_{i=1}^{N_Q}
\right).
\label{eq:app_prompt_reference}
\end{equation}
For controlled state $x_{t,\ell}$,
\begin{equation}
s_{t,\ell}=\|Q_\ell^\top x_{t,\ell}\|_2,
\quad
\nu_{t,\ell}=[\tau_\ell-s_{t,\ell}]_+.
\label{eq:app_support_deficit}
\end{equation}
Let $\ell^-$ denote the preceding monitored layer.  The intervention event is
\begin{equation}
I_{t,\ell}
=
\mathbf 1
\!\left[
\nu_{t,\ell}>\nu_{t,\ell^-}+\epsilon
\right].
\label{eq:app_event_trigger}
\end{equation}
The implementation records a MAD-normalized deficit for diagnostics, but the
reported controller uses the raw cross-layer increase above.  At an active
location,
\begin{equation}
\rho_{t,\ell}
=
I_{t,\ell}\min(\alpha\nu_{t,\ell},\Delta_{\max}),
\quad
x_{t,\ell}\leftarrow x_{t,\ell}+\rho_{t,\ell}n_{t,\ell}.
\label{eq:app_reference_repair}
\end{equation}
Because the update is inserted by a forward pre-hook, the current Transformer
block consumes the repaired state and the resulting representations populate
the KV cache.

\paragraph{Prefill-only and persistent policies.}
InVEST-P removes all hooks immediately after the single multimodal prefill.
The first response token is selected from the repaired prefill logits, and
all later tokens follow native greedy KV-cached decoding.  No semantic
readout, support measurement, or repair is performed during continuation.

For InVEST-PD, let $\mathcal A_0$ denote the prefill-active layers.  The
persistent frontier set is
\begin{equation}
\mathcal F_0
=
\left\{
\ell\in\mathcal A_0:
\operatorname{succ}_{\mathcal L_{\mathrm{pre}}}(\ell)
\notin\mathcal A_0
\right\},
\label{eq:app_frontier_layers}
\end{equation}
which retains the terminal layer of each maximal contiguous episode.  Dense
prefill hooks are removed and only layers in $\mathcal F_0$ remain active for
one-token cached forwards.

At cached generation step $t\geq1$, the retained prompt reference is
\begin{equation}
\eta_t=\max\!\left(\sqrt{\alpha},t^{-1/2}\right),
\quad
\tau_{t,\ell}^{\mathrm{PD}}=\eta_t\tau_\ell.
\label{eq:app_decode_retention}
\end{equation}
The schedule is exact at the start of continuation and relaxes to
$\sqrt{\alpha}$ for long outputs.  Define
$\nu_{t,\ell}^{\mathrm{PD}}
={\left[\tau_{t,\ell}^{\mathrm{PD}}-s_{t,\ell}\right]}_+$.
If $C_t$ is the repair norm already used for token $t$ and
$C_{\mathrm{cum}}$ is the cumulative continuation repair, then
\begin{equation}
\begin{aligned}
\rho_{t,\ell}^{\mathrm{PD}}
=\min\Bigl\{
&\alpha\nu_{t,\ell}^{\mathrm{PD}},
\Delta_{\max}\sqrt{\alpha},\\
&[\Delta_{\max}-C_t]_+,\\
&[\Delta_{\max}(1+\log t)-C_{\mathrm{cum}}]_+
\Bigr\}.
\end{aligned}
\label{eq:app_decode_budget}
\end{equation}
Thus the decode-stage layer cap, per-token budget, and continuation-wide
trust region are derived from the same $\alpha$ and $\Delta_{\max}$ used at
prefill; they are not additional tuned hyperparameters.

\begin{algorithm}[t]
\caption{Evidence construction and prefill intervention}
\label{alg:app_invest_prefill}
\begin{algorithmic}[1]
\REQUIRE Frozen LVLM, image $I$, instruction $Q$, $q_\tau$, $\alpha$,
$\Delta_{\max}$
\STATE Resolve $\mathcal L_{\mathrm{pre}}=(\ell_1,\ldots,\ell_M)$ and set
$\ell_a\leftarrow\ell_1$
\STATE Initialize $\mathcal A_0\leftarrow\varnothing$ and
$\nu_{\mathrm{prev}}\leftarrow0$
\STATE Start one multimodal prefill with hooks on $\mathcal L_{\mathrm{pre}}$
\FOR{$\ell$ in decoder order}
  \IF{$\ell=\ell_a$}
    \STATE Compute $S$, double-center it, and set
    $\sigma_i\leftarrow\max(1.4826\,\operatorname{MAD}(\widetilde S_{i:}),\epsilon)$
    \STATE Form $\pi_i$, center the instruction states, solve the weighted
    ridge systems, and cache $A$
  \ENDIF
  \STATE Build $E_\ell$, $Q_\ell$, $\tau_\ell$, and the contained selective
  direction $n_{0,\ell}$
  \STATE Compute $s_{0,\ell}$ and
  $\nu_{0,\ell}\leftarrow{[\tau_\ell-s_{0,\ell}]}_+$
  \IF{$\nu_{0,\ell}>\nu_{\mathrm{prev}}+\epsilon$}
    \STATE $\rho\leftarrow\min(\alpha\nu_{0,\ell},\Delta_{\max})$
    \STATE $x_{0,\ell}\leftarrow x_{0,\ell}+\rho n_{0,\ell}$;
    $\mathcal A_0\leftarrow\mathcal A_0\cup\{\ell\}$
  \ENDIF
  \STATE $\nu_{\mathrm{prev}}\leftarrow\nu_{0,\ell}$
\ENDFOR
\STATE Finish the prefill and return repaired logits, KV cache, cached
geometry, and $\mathcal A_0$
\end{algorithmic}
\end{algorithm}

\begin{algorithm}[t]
\caption{Inference policies after the repaired prefill}
\label{alg:app_invest_pd}
\begin{algorithmic}[1]
\REQUIRE Repaired prefill logits, KV cache, cached geometry, $\mathcal A_0$
\STATE Select the first response token greedily from the repaired prefill
logits
\IF{policy is InVEST-P}
  \STATE Remove all hooks and continue native cached greedy decoding
\ELSE
  \STATE Partition $\mathcal A_0$ into maximal contiguous episodes and retain
  their terminal layers as $\mathcal F_0$
  \STATE Replace dense prefill hooks with hooks on $\mathcal F_0$; set
  $C_{\mathrm{cum}}\leftarrow0$
  \FOR{cached one-token step $t=1,2,\ldots$}
    \STATE $\eta_t\leftarrow\max(\sqrt{\alpha},t^{-1/2})$,
    $C_t\leftarrow0$, and $\nu_{\mathrm{prev}}\leftarrow0$
    \FOR{$\ell\in\mathcal F_0$ in decoder order}
      \STATE Reuse cached $\tau_\ell$ and the implicit low-rank
      representation of $M_{0,\ell}$ to compute $s_{t,\ell}$,
      $n_{t,\ell}^{\mathrm{PD}}
      =\operatorname{normalize}(M_{0,\ell}x_{t,\ell})$, and
      $\nu_{t,\ell}^{\mathrm{PD}}$
      \IF{$\nu_{t,\ell}^{\mathrm{PD}}>\nu_{\mathrm{prev}}+\epsilon$}
        \STATE Compute $\rho_{t,\ell}^{\mathrm{PD}}$ using
        Equation~\eqref{eq:app_decode_budget}
        \STATE Update $x_{t,\ell}$, $C_t$, and $C_{\mathrm{cum}}$
      \ENDIF
      \STATE $\nu_{\mathrm{prev}}\leftarrow\nu_{t,\ell}^{\mathrm{PD}}$
    \ENDFOR
    \STATE Finish the cached forward, update the KV cache, and choose the next
    token greedily
  \ENDFOR
\ENDIF
\end{algorithmic}
\end{algorithm}

\paragraph{Implementation safeguards and complexity.}
The reference implementation uses float32 for geometry construction even
when the backbone runs in lower precision.  SVD determines numerical rank
with a machine-precision tolerance and falls back to reduced QR if needed.
A constant semantic-affinity row yields a uniform posterior; a failed
component weighting yields the radial direction; and a zero radial projection
uses a deterministic evidence-basis fallback.  These paths preserve span
containment and prevent division by zero.

The semantic affinity requires $O(N_Q N_V d)$ multiply--accumulate operations.
The current primal ridge implementation solves $N_Q$ positive-definite
systems of size $N_V$; it is performed once per sample, and the resulting
coordinate matrix is shared across depth and decoding.  At each monitored
layer, evidence construction costs $O(d N_V N_Q)$ before low-rank
orthogonalization.  Support and direction evaluation use only products with
$Q_\ell$ and the contained frame; the dense projector is never instantiated.
InVEST-P pays these costs only during the mandatory prefill.  InVEST-PD adds
low-rank matrix--vector products at the prompt-certified frontier layers but
adds neither another multimodal forward branch nor a repeated ridge solve.  End-to-end latency and effective throughput are reported in the main paper.

\section{Further Experimental Details}
\label{app:experimental_details}

\subsection{Environments}
\label{app:environments}

The main evaluations were run on single NVIDIA H100 GPUs with 96\,GB of memory per GPU.
The common software stack was Python~3.10.  Backbone inference used each checkpoint's
recommended half precision, while ridge solves, numerical-rank
factorization, and support calculations were performed in float32.  All model
parameters remained frozen, gradient computation was disabled, and KV caching
was enabled.  Exact package versions and evaluation commands are included in the given repository.

\subsection{Models}
\label{app:models}

InVEST requires a common internal interface--visual-token positions,
instruction-token positions, decoder blocks, final normalization, and the LM
head--but does not assume that every backbone exposes visual evidence in the
same way.  We therefore use a thin family-specific adapter for token-span
discovery and hook registration; the evidence construction, support monitor,
and repair equations remain unchanged.

\paragraph{LLaVA-1.5-7B/13B.}
LLaVA replaces one image placeholder with a contiguous sequence of projected
ViT patch embeddings before the LLaMA-family decoder.  The adapter infers the
expanded visual span from the placeholder expansion, identifies the text
positions after the image block, and attaches pre-hooks to the decoder layers.
The two scales share the same logic; hidden width, layer count, and LM-head
shape are obtained from the loaded checkpoint~\cite{llava15}.

\paragraph{Qwen2.5-VL-3B/7B/32B-Instruct.}
Qwen2.5-VL-Instruct uses dynamic-resolution visual encoding and token merging, so the
number of visual tokens varies across samples.  Its adapter reads the visual
boundaries produced by the multimodal processor rather than assuming a fixed
patch count.  Ridge dimension, numerical evidence rank, and cached bases are
therefore computed independently for each sample.  The 3B and 7B checkpoints
form the main comparison, while 32B is used to test scaling without changing
the controller~\cite{qwen25vl}.

\paragraph{InstructBLIP-Vicuna-7B.}
InstructBLIP first compresses image features with a Q-Former and projects the
resulting query embeddings into the Vicuna prefix.  We treat these projected
queries as the visual-state block, resolve the Vicuna decoder normalization
and LM head, and then apply the same semantic read, ridge reconstruction, and
support intervention.  This setting tests transfer from dense patch tokens to
a compact learned-query interface~\cite{instructblip}.

Across all families, the visual encoder, connector or Q-Former, decoder, and
output head remain frozen.  The adapter only exposes the token ranges and
modules required by the shared InVEST controller.

\subsection{Benchmarks and Metrics}
\label{app:benchmarks}

We evaluate visual faithfulness and retained general multimodal capability.
This subsection records the answer parsers, sample-level scores, and
aggregation rules used for the reported results.  Let $\mathbf 1[\cdot]$
denote the indicator function.  Unless stated otherwise, scores use a
$0$--$100$ scale and higher is better.  CHAIR is lower-is-better, and MME is
a point total rather than a percentage.

\paragraph{POPE.}
POPE~\cite{pope} evaluates object-existence hallucination with balanced
binary questions.  We use all 3,000 questions in each of the random, popular,
and adversarial subsets, for 9,000 questions in total.  The subsets differ in
how absent objects are sampled: uniformly, by category frequency, or by
co-occurrence with present objects.  Treating ``yes'' as the positive class,
\begin{equation}
\mathrm{Prec}
=
\frac{\mathrm{TP}}{\mathrm{TP}+\mathrm{FP}},
\quad
\mathrm{Rec}
=
\frac{\mathrm{TP}}{\mathrm{TP}+\mathrm{FN}}.
\label{eq:app_pope_pr}
\end{equation}
The two reported metrics are
\begin{equation}
\begin{aligned}
\mathrm{Acc}
&=
100\,
\frac{\mathrm{TP}+\mathrm{TN}}
{\mathrm{TP}+\mathrm{TN}+\mathrm{FP}+\mathrm{FN}},\\
F_1
&=
100\,
\frac{2\,\mathrm{Prec}\,\mathrm{Rec}}
{\mathrm{Prec}+\mathrm{Rec}}.
\end{aligned}
\label{eq:app_pope_acc_f1}
\end{equation}
Both accuracy and $F_1$ are reported separately for each subset.  The predicted
``yes'' ratio, $(\mathrm{TP}+\mathrm{FP})/N$, is retained as a diagnostic.
The parser keeps the response before the first period, removes commas, and
maps it to ``no'' if the resulting tokens contain \texttt{No}, \texttt{no},
or \texttt{not}; all other responses are mapped to ``yes.''

\paragraph{CHAIR.}
CHAIR~\cite{chair} evaluates object hallucination in free-form captions.
Generated nouns are tokenized and lemmatized, matched through the benchmark
synonym table, and mapped to the 80 MS COCO object categories.  For image
$n$, let $\mathcal O_n$ be the multiset of recognized generated object
mentions and let $\mathcal H_n\subseteq\mathcal O_n$ contain the mentions
unsupported by the union of COCO instance annotations and human-reference
object mentions.  For $N$ captions,
\begin{equation}
\begin{aligned}
\mathrm{CHAIR}_s
&=
\frac{100}{N}
\sum_{n=1}^{N}
\mathbf 1\!\left[|\mathcal H_n|>0\right],\\
\mathrm{CHAIR}_i
&=
100\,
\frac{\sum_{n=1}^{N}|\mathcal H_n|}
{\sum_{n=1}^{N}|\mathcal O_n|}.
\end{aligned}
\label{eq:app_chair_metrics}
\end{equation}
We randomly sample 500 images from the MS COCO validation split with seed~42
and freeze this manifest for all methods.  The prompt is ``Please describe
this image in detail.''  We use the NLTK tokenizer and lemmatizer and report
CHAIR-64 and CHAIR-512, corresponding to maximum generation lengths of 64
and 512 tokens.

\paragraph{MME.}
MME~\cite{mme} contains ten perception categories and four cognition
categories, with 2,374 yes/no questions arranged as 1,187 complementary
pairs.  Let $c_{g,1},c_{g,2}\in\{0,1\}$ indicate correctness for the two
questions in pair $g$.  For category $k$ with $G_k$ pairs,
\begin{equation}
S_k
=
\frac{1}{G_k}
\sum_{g=1}^{G_k}
\left[
100\,\frac{c_{g,1}+c_{g,2}}{2}
+
100\,\mathbf 1[c_{g,1}c_{g,2}=1]
\right].
\label{eq:app_mme_category}
\end{equation}
The first term is question accuracy and the second is $\mathrm{Acc}^{+}$,
which requires both complementary questions to be correct.  Each category
therefore has a maximum of 200 points.  The aggregate scores are
\begin{equation}
\begin{aligned}
S_{\mathrm{perception}}
&=\sum_{k\in\mathcal P}S_k,\\
S_{\mathrm{cognition}}
&=\sum_{k\in\mathcal C}S_k,\\
S_{\mathrm{MME}}
&=S_{\mathrm{perception}}+S_{\mathrm{cognition}}.
\end{aligned}
\label{eq:app_mme_total}
\end{equation}
Their maxima are 2,000, 800, and 2,800 points.  Predictions are lowercased,
stripped, and parsed with the LMMS-Eval-compatible yes/no prefix parser;
unparseable responses are counted as incorrect.

\paragraph{MM-Vet.}
MM-Vet~\cite{mmvet} contains 218 open-ended questions spanning recognition,
OCR, knowledge, language generation, spatial awareness, and mathematics.
For item $i$, the judge assigns a partial-credit value $r_i\in[0,1]$ from the
question, reference answer, and model prediction, without receiving the raw
image.  The aggregate is
\begin{equation}
S_{\mathrm{MM\text{-}Vet}}
=
\frac{100}{218}
\sum_{i=1}^{218}r_i.
\label{eq:app_mmvet_score}
\end{equation}
We use \texttt{GPT-4o-2024-11-20}; the reported judge-based score is
the mean of three independent evaluation passes over the same frozen
prediction file.  Capability scores use the same mean over all items carrying
the corresponding tag; because tags overlap, capability subsets are not a
partition.

\paragraph{MMVP.}
MMVP~\cite{mmvp} contains 300 two-choice questions organized into 150
visually contrasting pairs.  Let $c_i$ denote individual-question
correctness.  We compute
\begin{equation}
\begin{aligned}
A_{\mathrm{sample}}
&=
\frac{100}{300}\sum_{i=1}^{300}c_i,\\
A_{\mathrm{pair}}
&=
\frac{100}{150}\sum_{j=1}^{150}
\mathbf 1[c_{2j-1}=1\ \wedge\ c_{2j}=1].
\end{aligned}
\label{eq:app_mmvp_metrics}
\end{equation}
The tables report $A_{\mathrm{pair}}$.  The deterministic parser first
extracts an explicit option letter and otherwise accepts a unique match to an
option's text.  Unmatched outputs are incorrect.  We apply the fixed
answer-key corrections for one-indexed items 100 and 280, both to option A,
before scoring every method.

\paragraph{SEEDBench-2 Plus.}
SEEDBench-2 Plus~\cite{seedbench2plus} evaluates text-rich understanding with
2,277 four-choice questions from the Charts, Maps, and Webs categories.  The
first non-whitespace output character is interpreted as an option in
$\{\mathrm A,\mathrm B,\mathrm C,\mathrm D\}$; other outputs are incorrect.
The overall accuracy is
\begin{equation}
A_{\mathrm{SEED}}
=
\frac{100}{2277}
\sum_{i=1}^{2277}c_i.
\label{eq:app_seed_accuracy}
\end{equation}
Category and subtype accuracies are retained as diagnostics.

\paragraph{LLaVA-Bench-in-the-Wild.}
LLaVA-Bench-in-the-Wild~\cite{llava} contains 60 open-ended examples in
conversation, detailed-description, and complex-reasoning categories.  For
each example, the judge receives textual visual context, the question, a
reference response, and the evaluated response, and assigns both responses a
score from 1 to 10.  Let $u_i$ and $v_i$ denote the reference and evaluated
scores.  For subset $\mathcal D$,
\begin{equation}
S_{\mathrm{LLaVA\text{-}W}}(\mathcal D)
=
100\,
\frac{|\mathcal D|^{-1}\sum_{i\in\mathcal D}v_i}
{|\mathcal D|^{-1}\sum_{i\in\mathcal D}u_i}.
\label{eq:app_llava_wild_score}
\end{equation}
We use the same \texttt{GPT-4o-2024-11-20} judge and report the mean
of three independent evaluation passes over each frozen prediction file.

\paragraph{ScienceQA.}
ScienceQA~\cite{scienceqa} is evaluated on the ScienceQA-IMG test subset,
which contains 2,017 questions with an associated image.  The parser accepts
an exact option letter, a leading option marker, or an unambiguous phrase such
as ``the answer is B''; a letter is valid only when that option exists for the
sample.  Invalid outputs are incorrect.  The reported metric is
\begin{equation}
A_{\mathrm{SQA\text{-}IMG}}
=
\frac{100}{2017}
\sum_{i=1}^{2017}c_i.
\label{eq:app_scienceqa_accuracy}
\end{equation}
Subject and grade-level accuracies are retained as diagnostics.

\paragraph{TextVQA.}
TextVQA~\cite{textvqa} is evaluated on all 5,000 validation questions without
external OCR tokens.  Predictions and human answers are lowercased and
normalized by removing articles and most punctuation, canonicalizing number
words from zero through ten, and collapsing whitespace.  If $m_i$ is the
number of normalized human answers matching the prediction, then
\begin{equation}
a_i
=
\min\!\left(1,\frac{m_i}{3}\right),
\quad
A_{\mathrm{TextVQA}}
=
\frac{100}{5000}
\sum_{i=1}^{5000}a_i.
\label{eq:app_textvqa_accuracy}
\end{equation}
Empty or unparseable predictions are mapped to a fixed fallback string.
Simple any-match accuracy is retained only as a diagnostic.

For every benchmark, all methods use the same images, questions, item order,
prompts, conversation templates, generation limits, parsers, and evaluator
versions.  Model inference uses greedy decoding.  Re-running a judge does not
regenerate model predictions.

\subsection{Baselines}
\label{app:baselines}

We compare InVEST with the unmodified backbone, denoted
\textbf{Vanilla}, and five representative training-free hallucination
mitigation methods. The selected baselines cover contrastive decoding,
attention regulation, interaction-guided decoding, and internal
representation intervention.

\begin{itemize}
    \item \textbf{VCD} \cite{vcd} performs visual contrastive decoding by
    contrasting the output distributions obtained from the original image
    and a visually perturbed counterpart. It mitigates hallucination by
    reducing probability mass associated with predictions that remain
    strong under degraded visual evidence.

    \item \textbf{OPERA} \cite{opera} regulates generation using an
    over-trust penalty and a retrospection-allocation strategy. It aims to
    prevent the decoder from placing excessive trust in a small number of
    summary-token attention patterns.

    \item \textbf{PAI} \cite{pai} strengthens the contribution of visual
    information through training-free attention intervention during
    generation.

    \item \textbf{INTER} \cite{inter} applies interaction-guided sampling
    to regulate multimodal interactions during decoding and reduce
    visually unsupported continuations.

    \item \textbf{SPIN} \cite{spin} identifies and suppresses attention
    heads associated with image-insensitive generation, thereby reducing
    the contribution of internal components correlated with hallucination.

    \item \textbf{HulluEdit} \cite{hulluedit} estimates a visual
    subspace using weighted SVD and constructs an orthogonal
    prior subspace from a nonvisual text cache. It then suppresses
    prior-related hidden-state components.

    \item \textbf{BRACS} \cite{bracs} uses attention-based
    visual-grounding signals to guide hidden-state adjustments
    during decoding, aiming to reduce visually unsupported outputs.
\end{itemize}

For all evaluated baselines, we use their official implementations
and recommended default hyperparameters without additional tuning.
We retain the model-specific settings provided by each implementation
while matching backbone checkpoints, input images, prompts, maximum
generation lengths, and benchmark evaluators whenever applicable.
No benchmark-specific retuning is performed for the evaluated baselines,
and any model-specific adaptation is limited to the interfaces required to
access attention maps, hidden states, or generation functions, without
modifying the corresponding algorithmic configuration.

Accordingly, all empirical rankings reported in this work are
restricted to methods instantiated under this shared evaluation
pipeline; we do not import cross-paper results obtained with
unmatched backbones, decoding policies, or evaluation protocols.
Conceptual relationships to recent online internal-steering methods are
discussed separately in Appendix~E.3.  Relative to contrastive decoding and
externally calibrated steering, InVEST constructs its steering geometry
directly from the current image--instruction pair.

\subsection{Implementation Configurations}
\label{app:implementation_configurations}

\begin{table}[H]
\centering
\small
\setlength{\tabcolsep}{3.8pt}
\renewcommand{\arraystretch}{1.06}
\begin{tabular}{@{}p{0.45\columnwidth}p{0.45\columnwidth}@{}}
\toprule
Component & Setting used in all experiments \\
\midrule
Semantic grounding & Final norm and LM-head affinity \\
Affinity processing & Double centering and row-wise $1.4826\,\mathrm{MAD}$ scaling \\
Anchor / monitored layers & First valid layer / all valid layers \\
Prompt reference & Quantile $q_\tau=0.90$ \\
Event trigger & Increasing raw support deficit \\
Repair parameters & $\alpha=0.15$, $\Delta_{\max}=0.12$ \\
Ridge scale & $10^{-3}$ times the mean Gram diagonal \\
Selective modulation & Bounded by $\alpha^2$ and normalized by $1/\sqrt{r_\ell}$ \\
Numerics & Geometry in float32; $\epsilon=10^{-6}$ \\
Generation & Greedy decoding with KV cache \\
Default policy & InVEST-PD \\
\bottomrule
\end{tabular}
\caption{Shared InVEST configuration.  Architecture-specific adapters change
only how model internals are accessed, not the controller parameters or
layer-selection rule.}
\label{tab:default_configuration}
\end{table}

\paragraph{Shared configuration and layer policy.}
All reported results use the same frozen InVEST controller across model
families.  The architecture-specific adapters described in
Section~\ref{app:models} only expose the visual and instruction token ranges,
decoder blocks, final normalization, and LM head; they do not introduce
model-specific steering parameters.  During the single multimodal prefill,
InVEST monitors every decoder layer for which the expanded multimodal layout
can be resolved.  The first valid layer is used as the anchor layer $\ell_a$,
where the visual-coordinate matrix $A$ is computed once.  At later valid
layers, the current visual states are combined with the same coordinates to
form the layer-specific evidence basis.  Intervention layers are therefore
selected online by the support-deficit event in Equation~\eqref{eq:app_event_trigger},
rather than by a fixed layer list or test-set search.  For persistent decoding,
InVEST-PD retains only the terminal layer of each contiguous prompt-active
episode, as defined in Equation~\eqref{eq:app_frontier_layers}.

\paragraph{Evidence construction and numerical settings.}
At the anchor layer, the backbone's final normalization and LM head produce
the instruction--visual affinity matrix.  We double-center this matrix and
apply the row-wise robust scale in Equation~\eqref{eq:app_robust_scale} before
the softmax.  This normalization makes affinity rows from different
instruction tokens comparable and limits domination by a few extreme visual
coordinates; an effectively flat row falls back to the uniform posterior.
Instruction states are $\ell_2$-normalized and centered across instruction
positions, while visual states retain their native scale.  The ridge
coefficient is scaled to the current sample,
\begin{equation}
\lambda
=
10^{-3}\,
\operatorname{mean}
\!\left[
\operatorname{diag}
\!\left(V_{\ell_a}V_{\ell_a}^{\top}\right)
\right],
\label{eq:app_impl_ridge_scale}
\end{equation}
which avoids using an absolute regularization magnitude across backbones with
different residual scales.  Ridge solves and evidence-basis factorization are
performed in float32.  At each layer, a numerical-rank SVD produces the thin
basis $Q_\ell$, with reduced QR used as a numerical fallback.  The selective
frame is explicitly projected into $\operatorname{Range}(Q_\ell)$, and its
coefficient is divided by $\sqrt{r_\ell}$.  Degenerate evidence bases are left
unmodified, while a vanishing selective component falls back to the radial
in-span direction.

\paragraph{Support monitoring and inference policies.}
At each monitored layer, the prompt reference is the $0.90$ quantile of the
same-layer instruction-support distribution.  The event rule compares the
positive raw deficit $[\tau_\ell-s_{t,\ell}]_+$ with that of the preceding
monitored layer; the MAD-normalized deficit is retained only as a diagnostic.
An active event requests
$\min(0.15\,\nu_{t,\ell},0.12)$ directional progress along the unit vector in
Equation~\eqref{eq:app_contained_direction}.  InVEST-P removes all intervention
hooks after prefill, so the repaired prompt states populate the KV cache and
subsequent generation follows the native cached decoder.  InVEST-PD instead reuses the prompt-derived evidence bases, support
references, and implicitly represented selective operators at the frontier
layers.  The selective frame, component weights,
and modulation coefficient are fixed after prefill; at each generated token,
the current state's support and decision relevance are reevaluated through
the cached operator, yielding an updated steering direction and deficit.  It
does not recompute semantic affinities, ridge coordinates, visual features,
or evidence bases during generation.  Its temporal retention
and layer-, token-, and sequence-level repair budgets are
derived from the prefill constants through Equations~\eqref{eq:app_decode_retention}
and~\eqref{eq:app_decode_budget}, rather than tuned independently for each
backbone or benchmark.

\paragraph{Generation and reproducibility.}
All backbone parameters remain frozen, gradient computation is disabled, and
KV caching is enabled.  Predictions are generated once using greedy decoding
under Table~\ref{tab:default_configuration}.  The reference implementation
uses batch size one because the visual-token count, evidence rank, active
layers, and cached geometry are sample-dependent.  CHAIR-64 and CHAIR-512 use
maximum generation lengths of 64 and 512 tokens; all other prompts, length
limits, parsers, and evaluators follow Section~\ref{app:benchmarks}.

\section{Additional Experimental Results}
\label{app:add_results}

This section provides additional experimental results that complement
the main paper. We first report quantitative results under additional
generation settings and model configurations. We then analyze the
sensitivity of InVEST to its main hyperparameters, present further
qualitative examples, and provide additional details on inference
efficiency.

\subsection{More Quantitative Comparison}

\paragraph{CHAIR results with shorter generation.}
Table~\ref{app_tab:chair} extends the CHAIR evaluation in the main
paper by jointly reporting results under maximum generation lengths of
64 and 512 tokens, and further includes InstructBLIP-Vicuna-7B to assess
transfer across a Q-Former-based visual interface. Under the 64-token
setting, InVEST improves over the corresponding vanilla backbone in eight
of the ten model--metric comparisons and achieves the best result in six,
although it is not uniformly superior to all competing methods. In
contrast, the advantage becomes substantially more consistent under the
512-token setting, where InVEST obtains the lowest
$\mathrm{CHAIR}_{s}$ and $\mathrm{CHAIR}_{i}$ values across all five
backbones. For example, it reduces
$\mathrm{CHAIR}_{s}/\mathrm{CHAIR}_{i}$ from $51.80/14.29$ to
$47.00/12.28$ on LLaVA-1.5-7B and from $45.60/13.14$ to
$41.40/11.16$ on InstructBLIP-Vicuna-7B. This length-dependent pattern
is consistent with the intended role of persistent decoding: for short
responses, prefill steering already accounts for much of the available
correction and leaves limited opportunity for token-wise intervention,
whereas longer autoregressive trajectories expose more locations at which
visual support can deteriorate and be selectively restored. The results
therefore indicate that InVEST is particularly effective for long-form
generation, while retaining transferability across substantially different
multimodal interfaces.

\paragraph{Full MME comparison across backbones.}
Table~\ref{tab:full-mme} reports MME scores for all methods across
the four LLaVA and Qwen2.5-VL backbones evaluated in Table~3 of the main paper, including HulluEdit and BRACS. 
InVEST achieves the highest score on LLaVA-1.5-7B, LLaVA-1.5-13B, and Qwen2.5-VL-7B. On Qwen2.5-VL-3B, BRACS achieves the highest score (2171.83), followed by InVEST (2149.99).

\paragraph{General multimodal results on InstructBLIP.}
Table~\ref{app_tab:general-model-rows} extends the general multimodal
evaluation to InstructBLIP-Vicuna-7B. InVEST achieves the best or
tied-best result on six of the seven benchmarks, including substantial
improvements over the vanilla backbone on MME, MM-Vet, and
LLaVA-Bench-in-the-Wild. It also preserves the vanilla performance on
SEEDBench-2 Plus and TextVQA. These results indicate that the gains of
InVEST transfer to a Q-Former-based visual interface without degrading
the model's broader multimodal capabilities.

\paragraph{Full numerical results on Qwen2.5-VL-32B-Instruct.}
Table~\ref{tab:qwen32b} reports the exact scores underlying the radar
chart in Figure~4 of the main paper. On this substantially larger
backbone, InVEST improves over the vanilla model on seven of the eight
benchmarks and matches it on the remaining one (TextVQA), without any
retraining or global direction recalibration. The gains are most
pronounced on grounding-sensitive and hallucination-oriented metrics
(POPE $+2.96$, LLaVA-Bench-in-the-Wild $+2.80$, MME $+6.64$), while
option- or OCR-constrained tasks (ScienceQA, TextVQA) leave little room
and remain stable. This confirms that the sample-specific
support-utilization repair scales beyond smaller backbones.

\begin{table*}[!htbp]
\centering
\scriptsize
\renewcommand{\arraystretch}{1.06}
\setlength{\tabcolsep}{1.2pt}

\begin{tabularx}{\textwidth}{
  @{}
  >{\raggedright\arraybackslash}p{0.060\textwidth}
  *{20}{Y}
  @{}
}
\toprule
\multirow{3}{*}{Method}
& \multicolumn{10}{c}{Max\_length = 64}
& \multicolumn{10}{c}{Max\_length = 512} \\
\cmidrule(lr){2-11}
\cmidrule(lr){12-21}

& \multicolumn{2}{c}{LLaVA-7B}
& \multicolumn{2}{c}{LLaVA-13B}
& \multicolumn{2}{c}{Qwen-3B}
& \multicolumn{2}{c}{Qwen-7B}
& \multicolumn{2}{c}{InstructBLIP}
& \multicolumn{2}{c}{LLaVA-7B}
& \multicolumn{2}{c}{LLaVA-13B}
& \multicolumn{2}{c}{Qwen-3B}
& \multicolumn{2}{c}{Qwen-7B}
& \multicolumn{2}{c}{InstructBLIP} \\
\cmidrule(lr){2-3}
\cmidrule(lr){4-5}
\cmidrule(lr){6-7}
\cmidrule(lr){8-9}
\cmidrule(lr){10-11}
\cmidrule(lr){12-13}
\cmidrule(lr){14-15}
\cmidrule(lr){16-17}
\cmidrule(lr){18-19}
\cmidrule(lr){20-21}

& \multicolumn{1}{c}{$C_s$}
& \multicolumn{1}{c}{$C_i$}
& \multicolumn{1}{c}{$C_s$}
& \multicolumn{1}{c}{$C_i$}
& \multicolumn{1}{c}{$C_s$}
& \multicolumn{1}{c}{$C_i$}
& \multicolumn{1}{c}{$C_s$}
& \multicolumn{1}{c}{$C_i$}
& \multicolumn{1}{c}{$C_s$}
& \multicolumn{1}{c}{$C_i$}
& \multicolumn{1}{c}{$C_s$}
& \multicolumn{1}{c}{$C_i$}
& \multicolumn{1}{c}{$C_s$}
& \multicolumn{1}{c}{$C_i$}
& \multicolumn{1}{c}{$C_s$}
& \multicolumn{1}{c}{$C_i$}
& \multicolumn{1}{c}{$C_s$}
& \multicolumn{1}{c}{$C_i$}
& \multicolumn{1}{c}{$C_s$}
& \multicolumn{1}{c}{$C_i$} \\
\midrule

Vanilla
& 20.84 & 6.63
& 21.94 & 6.83
& 24.52 & 7.19
& 21.48 & 6.37
& 24.00 & 7.54
& 51.80 & 14.29
& 47.20 & 13.04
& 42.00 & 8.82
& 36.00 & 8.92
& 45.60 & 13.14 \\

VCD
& 20.32 & 7.31
& 21.22 & 6.57
& 23.76 & 7.03
& 20.82 & 6.23
& 24.62 & 7.85
& 50.80 & 14.52
& 46.80 & 13.22
& 40.60 & 8.65
& 35.40 & 8.78
& 45.80 & 13.25 \\

OPERA
& \textbf{17.48} & \textbf{6.09}
& \underline{19.03} & \underline{6.07}
& 22.91 & 6.84
& 19.91 & 6.04
& 24.15 & 7.58
& 50.60 & 14.32
& 47.00 & 13.08
& 40.20 & 8.52
& 34.20 & 8.75
& 45.40 & 13.05 \\

INTER
& \underline{18.54} & \underline{6.14}
& 19.25 & 6.21
& 22.52 & 6.78
& 19.49 & \underline{5.92}
& 23.82 & 7.42
& 50.20 & \underline{13.95}
& 46.80 & 12.98
& 39.60 & 8.42
& 34.20 & 8.68
& 44.80 & 12.88 \\

PAI
& 19.51 & 6.45
& 20.47 & 6.52
& 22.83 & 6.85
& 19.87 & 6.09
& \underline{23.68} & \underline{7.38}
& \underline{49.80} & 14.08
& \underline{46.60} & 12.85
& 39.80 & 8.48
& 34.40 & 8.72
& 44.60 & 12.82 \\

SPIN
& 18.79 & 6.17
& 19.84 & 6.28
& \underline{22.17} & \underline{6.72}
& \underline{19.06} & \underline{5.92}
& \textbf{23.52} & \textbf{7.28}
& 50.40 & 14.02
& \underline{46.60} & \underline{12.78}
& \underline{39.20} & \underline{8.35}
& \underline{33.80} & \underline{8.58}
& \underline{44.20} & \underline{12.68} \\

\midrule
\textbf{InVEST}
& 20.60 & 6.34
& \textbf{19.00} & \textbf{5.89}
& \textbf{11.00} & \textbf{4.67}
& \textbf{12.80} & \textbf{5.43}
& 24.40 & 7.79
& \textbf{47.00} & \textbf{12.28}
& \textbf{43.80} & \textbf{11.25}
& \textbf{36.40} & \textbf{7.35}
& \textbf{31.00} & \textbf{7.55}
& \textbf{41.40} & \textbf{11.16} \\
\bottomrule
\end{tabularx}

\caption{CHAIR caption-hallucination results across five LVLM
configurations under maximum generation lengths of 64 and 512 tokens.
$C_s$ and $C_i$ denote CHAIR$_s$ and CHAIR$_i$, respectively; lower
values are better. Bold and underlined values indicate the best and
second-best distinct results within each model and generation-length
setting, respectively.}
\label{app_tab:chair}
\end{table*}

\begin{table*}[t]
\centering
\small
\begin{tabular}{@{}lrrrr@{}}
\toprule
Method & LLaVA-1.5-7B & LLaVA-1.5-13B
       & Qwen2.5-VL-3B & Qwen2.5-VL-7B \\
\midrule
Vanilla   & \underline{1867.34} & \underline{1817.20}
          & 2143.23             & 2312.07 \\
VCD       & 1835.33             & 1671.51
          & 2080.00             & 2200.00 \\
OPERA     & 1828.72             & 1788.45
          & 2109.32             & 2305.45 \\
INTER     & 1616.60             & 1665.65
          & 2071.46             & 2290.75 \\
PAI       & 1734.68             & 1666.69
          & 2142.43             & 2247.72 \\
SPIN      & 1776.92             & 1792.22
          & 2133.77             & 2207.83 \\
HulluEdit & 1815.29             & 1812.69
          & 2088.00             & 2274.59 \\
BRACS     & 1795.78             & 1517.86
          & \textbf{2171.83}    & \underline{2320.13} \\
\midrule
\textbf{InVEST (Ours)}
          & \textbf{1891.24}    & \textbf{1817.91}
          & \underline{2149.99} & \textbf{2320.55} \\
\bottomrule
\end{tabular}
\caption{Total scores on the full MME benchmark across four
backbones. Higher is better. Bold and underlined values indicate
the best and second-best scores for each backbone, respectively.}
\label{tab:full-mme}
\end{table*}

\begin{table*}[!t]
\centering
{\small
\setlength{\tabcolsep}{1.8pt}
\renewcommand{\arraystretch}{1.02}

\begin{tabular*}{\textwidth}{@{\extracolsep{\fill}}
>{\centering\arraybackslash}m{2.35cm}
>{\raggedright\arraybackslash}m{3.05cm}
>{\centering\arraybackslash}m{1.30cm}
>{\centering\arraybackslash}m{1.25cm}
>{\centering\arraybackslash}m{1.15cm}
>{\centering\arraybackslash}m{1.15cm}
>{\centering\arraybackslash}m{1.15cm}
>{\centering\arraybackslash}m{1.15cm}
>{\centering\arraybackslash}m{1.45cm}
@{}}
\toprule
Model
& \multicolumn{1}{c}{Method}
& MME
& MM-Vet
& MMVP
& SEED
& LV-W
& SQA
& TextVQA \\
\midrule

\multirow{7}{2.35cm}{\centering LLaVA-1.5-7B}
& Vanilla
& \underline{1867.34}
& 27.43
& 32.67
& 41.02
& 51.20
& \underline{67.92}
& \underline{49.16} \\

& VCD
& 1835.33
& 27.75
& 30.00
& \underline{41.28}
& \underline{53.80}
& 67.87
& 46.47 \\

& OPERA
& 1828.72
& 28.45
& 32.67
& 41.15
& 50.50
& \underline{67.92}
& 44.97 \\

& INTER
& 1616.60
& \underline{29.03}
& 26.00
& 41.11
& \underline{53.80}
& 66.73
& 46.32 \\

& PAI
& 1734.68
& 28.44
& \textbf{34.00}
& 40.67
& 40.80
& 64.85
& 44.74 \\

& SPIN
& 1776.92
& 21.93
& 25.33
& 40.93
& 41.20
& 65.64
& 46.32 \\

\cmidrule(lr){2-9}
& \textbf{InVEST (Ours)}
& \textbf{1891.24}
& \textbf{29.49}
& \underline{33.33}
& \textbf{41.63}
& \textbf{55.40}
& \textbf{68.02}
& \textbf{49.24} \\

\midrule

\multirow{7}{2.35cm}{\centering LLaVA-1.5-13B}
& Vanilla
& \underline{1817.20}
& 29.94
& \underline{34.00}
& 44.44
& \underline{58.20}
& \underline{71.15}
& \underline{53.29} \\

& VCD
& 1671.51
& 23.72
& 27.33
& 43.92
& 52.70
& 70.35
& 46.77 \\

& OPERA
& 1788.45
& \underline{30.19}
& 33.33
& 43.92
& 53.40
& 71.00
& 45.81 \\

& INTER
& 1665.65
& 23.50
& 26.67
& \textbf{45.02}
& 56.10
& 70.30
& 49.05 \\

& PAI
& 1666.69
& 24.72
& 26.67
& 43.70
& 45.00
& 57.61
& 46.95 \\

& SPIN
& 1792.22
& 22.81
& \underline{34.00}
& \underline{44.53}
& 43.80
& 66.73
& 49.01 \\

\cmidrule(lr){2-9}
& \textbf{InVEST (Ours)}
& \textbf{1817.91}
& \textbf{31.93}
& \textbf{34.67}
& \underline{44.53}
& \textbf{59.10}
& \textbf{71.64}
& \textbf{53.34} \\

\midrule

\multirow{7}{2.35cm}{\centering Qwen2.5-VL-3B}
& Vanilla
& \underline{2143.23}
& 41.80
& \textbf{40.67}
& 68.16
& 79.85
& 78.53
& \underline{79.35} \\

& VCD
& 2080.00
& 38.15
& 36.00
& 66.40
& 78.32
& 78.43
& 72.67 \\

& OPERA
& 2109.32
& \underline{45.05}
& 38.00
& 68.03
& 79.45
& 79.18
& 78.51 \\

& INTER
& 2071.46
& 42.66
& 38.00
& 68.12
& \underline{80.84}
& 78.83
& 78.52 \\

& PAI
& 2142.43
& 43.21
& \underline{38.67}
& \underline{68.34}
& 79.68
& 79.22
& 78.15 \\

& SPIN
& 2133.77
& 40.05
& 36.67
& 68.03
& 79.35
& \underline{79.42}
& 78.23 \\

\cmidrule(lr){2-9}
& \textbf{InVEST (Ours)}
& \textbf{2149.99}
& \textbf{47.55}
& \underline{38.67}
& \textbf{68.38}
& \textbf{84.50}
& \textbf{81.21}
& \textbf{79.38} \\

\midrule

\multirow{7}{2.35cm}{\centering Qwen2.5-VL-7B}
& Vanilla
& \underline{2312.07}
& 45.06
& 52.00
& \textbf{70.05}
& 88.35
& 84.53
& \textbf{84.45} \\

& VCD
& 2200.00
& 49.18
& 42.00
& 68.16
& 86.45
& 84.83
& 78.00 \\

& OPERA
& 2305.45
& 55.83
& \underline{54.67}
& 69.92
& \underline{89.28}
& 84.78
& 82.48 \\

& INTER
& 2290.75
& \underline{57.44}
& \textbf{55.33}
& 69.83
& 88.12
& \underline{85.13}
& \underline{82.84} \\

& PAI
& 2247.72
& 45.37
& 50.67
& \underline{70.00}
& 87.35
& 84.43
& 80.79 \\

& SPIN
& 2207.83
& 46.28
& 50.67
& 69.65
& 86.82
& 84.18
& 60.08 \\

\cmidrule(lr){2-9}
& \textbf{InVEST (Ours)}
& \textbf{2320.55}
& \textbf{59.28}
& 52.00
& 69.92
& \textbf{93.40}
& \textbf{88.35}
& \textbf{84.45} \\

\midrule

\multirow{7}{2.35cm}{\centering
\shortstack{InstructBLIP}}
& Vanilla
& 1500.39
& \underline{22.66}
& \underline{3.33}
& \underline{26.00}
& \underline{49.48}
& 38.52
& \textbf{33.76} \\

& VCD
& 1477.06
& 22.57
& \underline{3.33}
& \textbf{26.13}
& 48.35
& \underline{39.17}
& 25.38 \\

& OPERA
& 1356.53
& 20.64
& 2.00
& 10.01
& 46.84
& 37.33
& \underline{30.81} \\

& INTER
& 1380.38
& 21.56
& 2.67
& 15.63
& 46.38
& 38.13
& 28.83 \\

& PAI
& 1447.22
& 20.27
& \underline{3.33}
& 21.96
& 47.68
& 38.47
& 28.14 \\

& SPIN
& \underline{1527.56}
& 21.61
& \underline{3.33}
& 15.85
& 46.57
& 37.73
& 28.29 \\

\cmidrule(lr){2-9}
& \textbf{InVEST (Ours)}
& \textbf{1550.26}
& \textbf{26.61}
& \textbf{4.00}
& \underline{26.00}
& \textbf{52.20}
& \textbf{40.46}
& \textbf{33.76} \\

\bottomrule
\end{tabular*}
}

\caption{General multimodal benchmark results across
LLaVA-1.5-7B, LLaVA-1.5-13B, Qwen2.5-VL-3B-Instruct,
Qwen2.5-VL-7B-Instruct, and InstructBLIP-Vicuna-7B.
Higher values are better for all metrics. Bold and underlined
values denote the best and second-best distinct results within
each backbone, respectively.}
\label{app_tab:general-model-rows}
\end{table*}

\subsection{Ablation Studies}
\label{sec:app_ablation}

\paragraph{Hyperparameter Sensitivity.}
We conduct a local sensitivity analysis around the default configuration
used in the main experiments on a fixed 560-question subset of MME
(14 categories $\times$ 20 complete yes/no pairs, LLaVA-1.5-7B,
greedy decoding). This analysis complements, but is separate from, the
component ablation on the full MME benchmark reported in Table~4 of the
main paper. All reported deltas are measured relative to the same default
configuration on this subset ($1935.0$).

Table~\ref{tab:hparam_sensitivity} varies one hyperparameter at a time.
Within this finite local grid, all evaluated alternatives yield
non-positive deltas relative to the default. The prompt-support quantile
$q_\tau$ degrades on both sides of $0.90$ ($-22.5$ at $0.75$/$0.80$ and
$-15.0$ at $0.95$): a lower threshold makes the barrier trigger too
permissive and over-intervenes, while a higher threshold misses genuine
support deficits. The repair gain $\alpha$ shows a symmetric drop of
$-22.5$ at both $0.10$ and $0.20$, indicating that the correction
magnitude should be neither too conservative nor too aggressive. For the
maximum update norm $\Delta_{\max}$, a looser cap ($0.24$, $-22.5$)
degrades more than a tighter one ($0.06$, $-15.0$), which supports the
bounded minimum-norm design. The ridge scale is stable at $10^{-3}$,
with both $10^{-4}$ and $10^{-2}$ yielding $-22.5$. Finally, removing
rank suppression entirely (exponent $0$) costs $-15.0$, whereas changing
the exponent from $0.5$ to $1.0$ leaves every answer unchanged
($\Delta=0$); this supports the presence of rank suppression rather than
the strict optimality of the exponent $0.5$.

We emphasize two caveats. First, this analysis is restricted to a fixed
560-question subset, and the reported differences are not corrected for
multiple comparisons; each perturbation is driven by only two to three
boundary pairs under the paired \texttt{ACC + ACC+} scoring, so small score
swings do not imply broad behavioral changes. Second, the results characterize
only local sensitivity around the default and should not be read as a claim
of global optimality or robustness across models, tasks, or generation
regimes. Consistent with Table~\ref{tab:default_configuration}, the same
default configuration is used across all reported model families and
benchmarks without model- or benchmark-specific retuning.

\begin{table}[!htbp]
\centering
\small
\setlength{\tabcolsep}{6pt}
\renewcommand{\arraystretch}{1.05}
\begin{tabular}{@{}lccc@{}}
\toprule
Benchmark & Vanilla & InVEST (Ours) & $\Delta$ \\
\midrule
MME               & $2423.68$ & $\mathbf{2430.32}$ & $+6.64$ \\
MM-Vet            & $60.58$   & $\mathbf{61.69}$   & $+1.11$ \\
MMVP              & $53.33$   & $\mathbf{54.67}$   & $+1.34$ \\
SEEDBench-2 Plus  & $72.02$   & $\mathbf{72.42}$   & $+0.40$ \\
LLaVA-Bench       & $110.40$  & $\mathbf{113.20}$  & $+2.80$ \\
ScienceQA         & $92.49$   & $\mathbf{92.52}$   & $+0.03$ \\
TextVQA           & $\mathbf{78.61}$ & $\mathbf{78.61}$ & $\phantom{+}0.00$ \\
POPE              & $89.01$   & $\mathbf{91.97}$   & $+2.96$ \\
\bottomrule
\end{tabular}
\caption{Full numerical results on Qwen2.5-VL-32B-Instruct,
corresponding to the radar chart in Figure~4 of the main paper.
Higher is better for all metrics; $\Delta$ is the improvement
of InVEST over the vanilla backbone.}
\label{tab:qwen32b}
\end{table}

\begin{table}[!htbp]
\centering
\footnotesize
\setlength{\tabcolsep}{2.5pt}
\begin{tabularx}{\columnwidth}{@{}Z c Z Z@{}}
\toprule
Hyperparameter & Default & Alternatives & Diagnostic $\Delta$ \\
\midrule
Support quantile $q_\tau$ & $0.90$ & $0.75$/$0.80$/$0.95$ & $-22.5$/$-22.5$/$-15.0$ \\
Repair gain $\alpha$      & $0.15$ & $0.10$/$0.20$        & $-22.5$/$-22.5$ \\
Update cap $\Delta_{\max}$& $0.12$ & $0.06$/$0.24$        & $-15.0$/$-22.5$ \\
Ridge scale               & $10^{-3}$ & $10^{-4}$/$10^{-2}$ & $-22.5$/$-22.5$ \\
Rank exponent             & $0.5$  & $0$/$1.0$            & $-15.0$/$0.0$ \\
\bottomrule
\end{tabularx}
\caption{Hyperparameter sensitivity of InVEST on a fixed 560-question
subset of MME (LLaVA-1.5-7B). $\Delta$ is measured relative to the
default configuration used in the main experiments. The table reports a
finite local sensitivity analysis rather than the full-MME component
ablation in the main paper.}
\label{tab:hparam_sensitivity}
\end{table}

\paragraph{Ablation on Repair Magnitude and Trigger--Magnitude Coupling.}
A central design choice in InVEST is that the repair is
\emph{deficit-adaptive}: it is applied only when a visual-support deficit
is detected, and its magnitude scales with the estimated deficit rather
than being a constant. We isolate this choice with three controls on the
same fixed 560-question subset of MME
(LLaVA-1.5-7B, greedy decoding). All
$\Delta$ values are measured against the default (canonical)
configuration ($1935.0$), and the 95\% confidence intervals are obtained
from the category-stratified MME-pair bootstrap ($2{,}000$ resamples).
$\widehat{P}_{\mathrm{boot}}$ denotes the empirical probability that the
ablated variant scores at least as high as the default.

\begin{table}[!t]
\centering
\footnotesize
\setlength{\tabcolsep}{2pt}
\renewcommand{\arraystretch}{1.05}

\begin{tabularx}{\columnwidth}{@{}Z r r c Z r@{}}
\toprule
Variant & MME & $\Delta$ & Pairs & 95\% CI
& $\widehat{P}_{\mathrm{boot}}$ \\
\midrule
InVEST (Ours)
& $1935.0$ & -- & $0$ & $[0.0,0.0]$ & $1.000$ \\

Intrinsic magnitude
& $1920.0$ & $-15.0$ & $2$ & $[-37.5,0.0]$ & $0.126$ \\

Fixed magnitude $0.03$
& $1905.0$ & $-30.0$ & $4$ & $[-60.0,-7.5]$ & $0.019$ \\

Always-steer, fixed $0.03$
& $1910.0$ & $-25.0$ & $4$ & $[-52.5,-2.5]$ & $0.017$ \\
\bottomrule
\end{tabularx}

\caption{Repair-magnitude and trigger--magnitude ablations on the same
fixed 560-question subset of MME (LLaVA-1.5-7B). Both fixed-magnitude
variants have bootstrap intervals strictly below zero, supporting a
deficit-adaptive repair over constant-magnitude or unconditional
intervention.}
\label{tab:repair_magnitude}
\end{table}

Replacing the deficit-adaptive magnitude with a constant repair norm of
$0.03$ yields the largest drop ($-30.0$, $[-60.0,-7.5]$,
$\widehat{P}_{\mathrm{boot}}=0.019$), indicating that \emph{how much} to
restore should track the estimated deficit rather than being fixed a
priori. Removing the selective trigger and steering every token with the
same fixed magnitude also degrades performance significantly ($-25.0$,
$[-52.5,-2.5]$, $\widehat{P}_{\mathrm{boot}}=0.017$), confirming that
unconditional intervention is harmful and that gating on a detected
deficit is necessary. The intrinsic (un-scaled) magnitude produces a
milder, directional drop ($-15.0$) whose interval touches zero, so we
report it as a consistent negative direction rather than an independently
significant effect. Together these controls motivate the selective,
deficit-adaptive repair rule; they do not establish the global optimality
of any particular closed-form update, which we treat as a local
minimum-norm solution under the given evidence-contained direction and
relaxed barrier.

\section{Related Work}
\label{app:related_work}

\subsection{LVLMs and Visual Hallucinations}

Large Vision-Language Models (LVLMs) typically consist of a visual
encoder, a cross-modal projection module, and a large language model
backbone. They map visual features into a set of visual tokens, which are
concatenated with text tokens and fed into the decoder, thereby unifying
multimodal understanding and generation under a single autoregressive
framework~\cite{llava,qwen2vl}. This paradigm has driven significant
progress on tasks such as image captioning, visual question answering,
and referring expression comprehension, but it also inherits and
amplifies the inherent reliability issues of large language models.

\emph{Visual hallucination} refers to model-generated content that is
inconsistent with the visual evidence, and it generally manifests in
three forms: object hallucination (describing objects absent from the
image), attribute hallucination (incorrect color, count, material, or
other attributes), and relation hallucination (incorrect spatial or
semantic relations)~\cite{hulluedit,pope}. To quantify this phenomenon,
POPE measures the hallucination rate through binary yes/no questions on
object existence~\cite{pope}, CHAIR measures the proportion of objects in
a generated caption that are not present in the image, and comprehensive
benchmarks such as MME and MMBench further assess reliability while
requiring the preservation of general capabilities. Hallucination is
commonly attributed to an over-reliance on the \emph{language prior}: the
object co-occurrence statistics in the training corpus form a strong prior
in the decoder, and when the visual evidence is weak or conflicts with
this prior, the model tends to generate along textual statistics rather
than the current visual evidence~\cite{vcd,revis}. In addition, phenomena
such as the gradual dilution of visual features in deep decoder layers and
the over-concentration of attention on a few tokens are also believed to
aggravate the loss of the evidence signal~\cite{opera,core_visual}.

\subsection{Hallucination Mitigation in LVLMs}

\subsubsection{Training-Time Alignment}

One line of work aligns model outputs with visual evidence through
retraining. Representative LLM alignment approaches include
reinforcement learning from human feedback
(RLHF)~\cite{ouyang2022training}, direct preference optimization
(DPO)~\cite{rafailov2023direct}, and reinforcement learning with
verifiable rewards
(RLVR)~\cite{shao2024deepseekmath,zeng2026svpo,zhang2026vfpo}.
In multimodal settings, preference datasets and verifiable visual
feedback encourage image-grounded responses
~\cite{sun2024aligning,rlhf_hallu,wang2026vicrit,hou2026ves}.
Other work strengthens visual dependence through finer-grained
visual instruction tuning or additional grounding supervision.
These approaches require parameter updates and additional training
resources, and are generally tied to the backbone being optimized.

\subsubsection{Inference-Time Intervention}

Another line of work regulates model behavior at inference time while keeping the backbone parameters fixed~\cite{vcd,core_visual,ding2026w2s,revis}.
\emph{Contrastive decoding} suppresses
hallucination by contrasting the original distribution with a perturbed
one (e.g., from a noised image or a pure language prior), as exemplified
by VCD and ICD~\cite{vcd,icd}. \emph{Attention-based} methods redistribute
or penalize anomalous attention patterns; for instance, OPERA penalizes
over-confident aggregation tokens and rolls back during beam search~\cite{opera}. 
A recent direction turns to \emph{activation / latent
steering} directly on the hidden states: it extracts an
``anti-hallucination'' direction from the model's internal representations and injects it into the hidden states of specific layers during the forward pass, correcting generation at a small computational
cost~\cite{revis,hulluedit,dmas,wang2026diffusteer,prefill_intervention}. In addition, some
work approaches the problem from the visual side, guiding the model toward
the correct regions via vision-guided attention or by mining internal
signals from the ViT stage and core visual
regions~\cite{tell_model,core_visual}.  InVEST belongs to this
inference-time steering line, but differs in how query-conditioned evidence is
constructed from the current image--instruction pair and how intervention
locations are selected from the evolving support trajectory, as detailed in
Section~\ref{app:mechanistic_steering}.

\subsection{Mechanistic Interpretability and Representation Steering}
\label{app:mechanistic_steering}

A recent body of work understands and intervenes in the internal
computation of LVLMs from a \emph{mechanistic interpretability}
perspective. Logit-lens-style analyses find that the semantic tendency of
an intermediate hidden state can be read out by unembedding it: visual
tokens, once unembedded, reveal a semantic confidence related to the image
content~\cite{tell_model}, while instruction hidden states (e.g., the
penultimate layer) assign higher logit-lens confidence to concepts that
genuinely exist in the image, a signal that can serve as a hallucination
detector~\cite{ils}. These observations reveal an important fact: the
evidence signal needed for correction is often already implicit in the
model's internal representation of the current input itself.

At the intervention level, representation-steering methods differ along
three main axes: the source of the steering signal, when its geometry is
constructed, and where the edit is applied.  Revis constructs an orthogonal
visual direction and uses calibration to identify sparse intervention
depths~\cite{revis}.  Dynamic Multimodal Activation Steering builds a
semantic database of truthfulness vectors together with visual-perception
vectors and retrieves context-matched directions during inference~\cite{dmas}.
HulluEdit instead estimates sample-adaptive visual-evidence and anti-prior
subspaces online through weighted SVD, enabling reference-free, single-pass
subspace editing~\cite{hulluedit}.  Prefill-Time Intervention derives
modality-specific directions for key and value representations and applies a
one-time edit to the prefill KV cache before autoregressive decoding
begins~\cite{prefill_intervention}.  BRACS monitors an explicit grounding
barrier and applies an adaptive closed-form hidden-state correction only when
grounding deteriorates~\cite{bracs}.

Among these approaches, HulluEdit is most closely related
to InVEST in its online, sample-adaptive subspace construction,
whereas BRACS is most closely related in its
deterioration-aware closed-form intervention. Together, they
delineate complementary aspects of the internal-steering
design space. The distinguishing feature of InVEST is not
any single component in isolation, but the coupling of four
design choices through a single query-conditioned evidence
geometry: semantic coordinates are read through the frozen
LM head, reconstructed from the current visual states to form
an image-supported evidence span, monitored against
prompt-calibrated support across decoder depth, and
selectively reinforced through an event-triggered minimum-norm
update confined to the same span. Because this geometry is
constructed from the current image--instruction pair, the
resulting online subspace is instruction-conditioned at the
coordinate level, while intervention locations are determined
by the sample-specific support trajectory rather than a fixed
layer schedule. This design requires neither a dataset-level
direction bank nor an additional multimodal forward branch
at inference time.

Related work on visual memory and token compression for streaming and
long-video understanding~\cite{visual_memory,fluxmem} targets a different
efficiency problem that is orthogonal to our hallucination-mitigation
goal, and is therefore not discussed further here.

\section{Limitations and Future Work}
\label{sec:limitations}

InVEST is designed primarily for \emph{evidence-utilization} failures: it
restores the influence of visual information that is already encoded in the
intermediate states of a frozen LVLM but becomes insufficiently reflected in
the evolving decision state. Accordingly, it cannot recover evidence that was
never acquired by the visual encoder or multimodal connector, as may occur for
very small, heavily occluded, low-resolution, or intrinsically ambiguous
content. This limitation delineates the intended scope of the method rather
than contradicting its premise. A natural extension is to combine
sample-specific internal steering with complementary perception mechanisms,
such as adaptive-resolution processing, selective region refinement, or
stronger visual encoders, while preserving the training-free and
single-trajectory nature of the controller.

The current implementation requires white-box access to visual and
instruction token positions, intermediate decoder states, the final
normalization layer, and the LM head. Nevertheless, the same controller
operates consistently across projected patch-token prefixes, dynamically
merged visual tokens, and Q-Former-compressed representations using only
lightweight architecture-specific adapters. This cross-family transfer
suggests that InVEST depends primarily on the availability of an identifiable
visual-state block, rather than on any particular multimodal interface.
Future work may further reduce this architectural dependence through
standardized intervention APIs, batched sample-specific subspaces, fused
low-rank kernels, and more efficient frontier-layer execution. For long-form
generation, InVEST-PD currently reuses prompt-derived geometry and
prompt-certified frontier layers; selective basis refresh, token-dependent
frontier expansion, and temporally adaptive support references may better
track gradual changes in the generated content without reconstructing the
full multimodal trajectory.

Our experiments focus on single-image inputs under deterministic greedy
decoding. Extending the analysis to multi-image reasoning, long-video
understanding, multi-turn interaction, and stochastic decoding would more
fully clarify when internal evidence should be preserved, refreshed, or
reconstructed over longer contexts. It would also be valuable to study
finer-grained failure modes, including attribute, relation, counting,
spatial, and temporal hallucinations, as well as more challenging settings
in which multiple pieces of visual evidence must be composed across
generation steps. These directions may help determine whether the same
construct--monitor--steer principle can support reliable multimodal
reasoning beyond the single-turn image setting.

More broadly, InVEST points to a general perspective on reliable multimodal
generation: a model's internal trajectory can serve not only as an object of
post-hoc interpretation, but also as the substrate for inference-time control.
By converting sample-specific visual evidence into an explicit geometric
representation and using its evolution to determine when and how to intervene,
InVEST connects mechanistic analysis with actionable state-space steering.
Within the present scope, the results show that query-conditioned evidence can
be constructed, monitored, and selectively reinforced from the model's own
multimodal computation without parameter training, external calibration data,
or an additional multimodal forward branch. This endogenous,
trajectory-aware view may provide a broader foundation for interpretable and
efficient control in multimodal reasoning, long-horizon interaction, and
embodied decision making, where reliable behavior depends on preserving,
updating, and reusing task-relevant evidence throughout an evolving
computation.

\end{document}